\documentclass{article} 
\usepackage{iclr2027_conference,times}

\ifdefined\pdfsuppressptexinfo
\fi

\usepackage{amsmath,amsfonts,bm}

\def\eqref#1{equation~\ref{#1}}

\def\1{\bm{1}}

\DeclareMathAlphabet{\mathsfit}{\encodingdefault}{\sfdefault}{m}{sl}
\SetMathAlphabet{\mathsfit}{bold}{\encodingdefault}{\sfdefault}{bx}{n}

\newcommand{\E}{\mathbb{E}}

\newcommand{\R}{\mathbb{R}}

\usepackage{amsmath,amssymb,amsthm,mathtools}
\usepackage{thmtools,thm-restate}
\usepackage{booktabs}
\usepackage{hyperref}
\usepackage{url}
\usepackage[capitalise,noabbrev]{cleveref}
\usepackage{xspace}
\usepackage{graphicx}
\usepackage{subcaption}
\usepackage{wrapfig}
\usepackage{needspace}
\usepackage{algorithm}
\usepackage{algorithmic}
\usepackage{xcolor}
\usepackage{multirow}
\usepackage{makecell}
\usepackage{pifont}
\usepackage{titletoc} 
\titlecontents{apsection}
  [0em]
  {\addvspace{3pt}\bfseries}
  {\makebox[3em][l]{\thecontentslabel}}
  {}
  {\titlerule*[0.6em]{.}\contentspage}

\titlecontents{apsubsection}
  [1.2em]
  {}
  {\makebox[3.3em][l]{\thecontentslabel}}
  {}
  {\titlerule*[0.6em]{.}\contentspage}

\newcommand{\valstd}[2]{$#1${\tiny $\pm #2$}}

\definecolor{revgreen}{RGB}{0,128,0}
\definecolor{revorange}{RGB}{220,110,0}

\newcommand{\ours}{MaxCD\xspace}
\newcommand{\bs}[1]{\boldsymbol{#1}}

\theoremstyle{remark}

\title{Compositional Diffusion with Maximal-Noise \\ Transitions for Long-Horizon Planning}

\author{Anonymous authors}
\author{%
  Kyowoon Lee$^{1}$ \quad Haedong Jeong$^{2}$ \\
  \\
  $^{1}$~Ajou University \quad $^{2}$~Sogang University
}

\iclrfinalcopy 
\begin{document}

\maketitle

\begin{abstract}
Compositional diffusion planners generate long-horizon trajectories by composing short local plans that are denoised jointly and kept consistent on their overlaps.
However, when local plan distributions are multimodal, averaging incompatible local modes can produce infeasible composed plans.
We attribute the persistence of mode-averaging to the predicted noise direction retained in the sampling transition.
To address this challenge, we propose \emph{Maximal-Noise Compositional Diffusion} (MaxCD), a \emph{training-free} method that modifies sampling transitions on the overlaps. MaxCD constructs the next noisy state from the denoised estimate and fresh Gaussian noise, removing the predicted noise direction without additional denoiser evaluations.
We additionally introduce a spectral split that applies maximal-noise transitions to low-frequency components and retains the original transition on high-frequency components to preserve fine details.
Experiments demonstrate that MaxCD substantially improves long-horizon planning performance on OGBench and the visual consistency of compositional panorama generation.
Project website at \textcolor{magenta}{\url{https://max-comp-diffusion.github.io/}}.
\end{abstract}

\section{Introduction}
\label{sec:intro}

Diffusion planners model distributions over entire trajectories and have shown strong performance on offline reinforcement learning benchmarks \citep{janner2022planning,ajay2023is,liang2023adaptdiffuser}. However, directly training these models for long-horizon tasks is challenging, as collecting demonstrations covering diverse start and goal configurations is expensive \citep{lee2025scots,chen2025extendable,luo2025generative}. Building on compositional generative modeling \citep{du2020compositional,du2023reduce}, recent approaches compose overlapping local plans from pretrained short-horizon diffusion models at inference time \citep{mishra2023generative,luo2025generative,mishra2026compositional,sun2026energy}. The local plans are denoised jointly, with information propagated through their overlaps to encourage consistency. This approach also applies to panoramic image generation, where overlapping image patches are jointly denoised using a pretrained image diffusion model \citep{bartal2023multidiffusion,zhang2023diffcollage,lee2023syncdiffusion,kim2024synctweedies}.

However, when local plan distributions are multimodal, neighboring local plans may be denoised towards incompatible modes. For example, in a maze with multiple corridors connecting the start and the goal, the local plans containing these endpoints may follow different corridors. A local plan conditioned on both through its overlaps may then be denoised towards an average of these incompatible local modes, producing a trajectory in a low-density region between the modes. This failure, known as \emph{mode-averaging} \citep{mishra2026compositional}, produces infeasible composed plans even when the individual modes correspond to feasible local behavior.
Existing methods address these inconsistencies through search, guidance, or changes to the composition rule, while retaining the sampling transition of the base sampler. CDGS \citep{mishra2026compositional} combines population-based search with iterative resampling and likelihood-based pruning, requiring additional denoiser evaluations. ECD \citep{sun2026energy} constructs a global energy from local bridge potentials and uses its negative gradient to correct the composed plan. For panoramic image generation, SyncDiffusion \citep{lee2023syncdiffusion} encourages consistency across windows using gradients of a perceptual loss computed between their denoised image predictions. These methods differ in how they correct the composed plan, but all of them retain the predicted noise direction in the transition, which we identify as a cause of the persistence of mode-averaging.

\begin{wrapfigure}{r}{0.49\textwidth}
    \vspace{-0.2\baselineskip}
    \centering
    \includegraphics[width=0.97\linewidth]{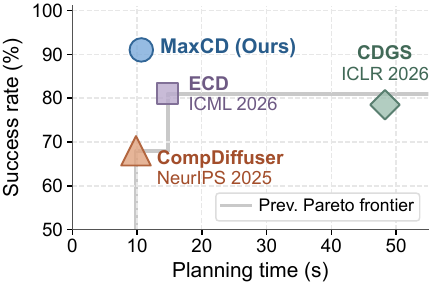}\par
    \vspace{-0.7\baselineskip}
    \caption{\textbf{Planning success and runtime.} Success rates and per-plan runtimes averaged over \texttt{PointMaze-Giant-Stitch} and \texttt{AntMaze-Giant-Stitch}, using the results in \cref{tab:planning_time}.}
    \label{fig:planning_tradeoff}
    \vspace{-0.6\baselineskip}
\end{wrapfigure}

In this paper, we investigate how the sampling transition affects the persistence of mode-averaging.
The predicted noise direction retained by the transition carries information from the current noisy state into the next.
Our analysis shows that retaining this direction can increase the probability of remaining in a mode-averaged region across denoising steps.
To address this challenge, we propose \emph{Maximal-Noise Compositional Diffusion} (\ours), a \emph{training-free} method that applies maximal-noise transitions to the overlaps of local plans.
\ours{} constructs the next noisy state on these overlaps from the denoised estimate and fresh Gaussian noise, followed by denoising conditioned on neighboring local plans.
We additionally introduce a spectral split that applies maximal-noise transitions to low-frequency components and retains the original transition on high-frequency components to preserve fine details.
\ours{} retains the original composition rule and requires no additional denoiser evaluations.

Our main contributions are as follows:
\textbf{(1)} We analyze how retaining the predicted noise direction contributes to the persistence of mode-averaging.
\textbf{(2)} We propose \emph{Maximal-Noise Compositional Diffusion} (\ours), a training-free method that modifies transitions on the overlaps of local plans and uses a spectral split to preserve fine details, without additional denoiser evaluations.
\textbf{(3)} We demonstrate that \ours{} improves the success rate of CompDiffuser on long-horizon planning tasks from OGBench \citep{park2025ogbench} and the consistency of panoramic image generation.

\section{Background}
\label{sec:background}

\subsection{Planning with Diffusion Models}
\label{sec:diffusion_planning}
Diffusion probabilistic models \citep{ho2020denoising} learn a data distribution by defining a forward process that gradually adds Gaussian noise and a reverse process that recovers the clean data.
Given a clean trajectory $\bs{\tau}^{(0)} \sim p(\bs{\tau})$, the forward process produces increasingly noisy versions $\bs{\tau}^{(1)}, \ldots, \bs{\tau}^{(T)}$ via
\begin{align}
	\label{eq:forward}
	\bs{\tau}^{(t)} = \sqrt{\alpha_t}\, \bs{\tau}^{(0)} + \sqrt{1 - \alpha_t}\, \bs{\epsilon}, \quad \bs{\epsilon} \sim \mathcal{N}(\mathbf{0}, \mathbf{I}),
\end{align}
where $\alpha_1 > \alpha_2 > \cdots > \alpha_T \approx 0$ is a decreasing noise schedule.
A network $\bs{\epsilon}_\theta(\bs{\tau}^{(t)}, t)$ is trained to predict the noise by minimizing $\E[\| \bs{\epsilon} - \bs{\epsilon}_\theta(\bs{\tau}^{(t)}, t) \|^2]$, and a sample is generated by starting from $\bs{\tau}^{(T)} \sim \mathcal{N}(\mathbf{0}, \mathbf{I})$ and applying a learned reverse transition $T$ times.
Diffuser \citep{janner2022planning} applies this framework to trajectory planning by training the model on trajectories $\bs{\tau} = (\mathbf{s}_0, \mathbf{a}_0, \mathbf{s}_1, \mathbf{a}_1, \ldots)$ from offline data.
Goal-conditioned planning generates trajectories conditioned on specified start and goal states.
These constraints can be imposed through inpainting, which fixes the corresponding state coordinates at each denoising step \citep{janner2022planning}.

\subsection{Compositional Diffusion with Local Plans}
\label{sec:comp_diffusion}
Compositional diffusion generates long-horizon plans by composing overlapping local plans from a pretrained short-horizon diffusion model \citep{mishra2023generative,zhang2023diffcollage,luo2025generative}.
Consider a global plan $\bs{\tau} = (x_1, \ldots, x_N) \in \R^{N \times D}$ composed of $M$ overlapping local plans $y_1, \ldots, y_M$, where each $x_i \in \R^D$ is a state or a state-action pair.
Each local plan covers a contiguous subsequence of $\bs{\tau}$, and adjacent local plans share variables over their overlaps.
The local plans are denoised jointly using a shared noise-prediction network $\bs{\epsilon}_\theta(y_j^{(t)}, t)$.
Some methods couple the local plans by averaging noise predictions in overlapping regions at each denoising step \citep{mishra2023generative,zhang2023diffcollage,mishra2026compositional}.
In CompDiffuser \citep{luo2025generative}, each local plan maintains its own noisy state and is conditioned on the noisy overlaps of its neighbors.
The first and last local plans are additionally conditioned on the start and goal states, respectively.
When local plan distributions are multimodal, the denoised estimates on the overlaps can lie between incompatible modes in low-density regions, resulting in infeasible composed plans.
This failure is known as \emph{mode-averaging} \citep{mishra2026compositional}.

\subsection{Denoised Estimates and Sampling Transitions}
\label{sec:ddim_family}
Given a noisy local plan $y_j^{(t)}$, Tweedie's formula \citep{robbins1992empirical,chung2023diffusion} gives the posterior mean of the clean local plan under the forward process in \cref{eq:forward}:
\begin{align}
	\label{eq:tweedie}
	\E[y_j^{(0)} \mid y_j^{(t)}]
	&= \frac{1}{\sqrt{\alpha_t}} \bigl( y_j^{(t)} + (1 - \alpha_t) \nabla_{y_j^{(t)}} \log p(y_j^{(t)}) \bigr) \nonumber \\
	&\approx \frac{1}{\sqrt{\alpha_t}} \bigl( y_j^{(t)} - \sqrt{1 - \alpha_t}\, \bs{\epsilon}_\theta(y_j^{(t)}, t) \bigr)
	\eqqcolon \hat{y}_{j,0}^{(t)},
\end{align}
where $\hat{y}_{j,0}^{(t)}$ denotes the denoised estimate of the clean local plan.
We consider sampling transitions that combine the denoised estimate, a predicted noise direction, and fresh Gaussian noise \citep{ho2020denoising,song2021denoising}:
\begin{align}
	\label{eq:ddim}
	y_j^{(t-1)}
	= \underbrace{\sqrt{\alpha_{t-1}}\,\hat{y}_{j,0}^{(t)}}_{\text{denoised estimate}}
	+ \underbrace{\sqrt{1-\alpha_{t-1}-\sigma_t^2}\,\bs{\epsilon}_\theta(y_j^{(t)},t)}_{\text{predicted noise direction}}
	+ \underbrace{\sigma_t\,\mathbf{z}}_{\text{fresh noise}},
\end{align}
where $\alpha_0=1$, $0\le\sigma_t\le\sqrt{1-\alpha_{t-1}}$, and $\mathbf{z}\sim\mathcal{N}(\mathbf{0},\mathbf{I})$ is sampled independently at each transition.
The second term retains the predicted noise direction, while the third introduces fresh noise with standard deviation $\sigma_t$.
Increasing $\sigma_t$ reduces the coefficient of the retained direction without changing the denoised estimate in the update.
This family includes deterministic DDIM sampling at $\sigma_t = 0$ and DDPM sampling with the posterior variance \citep{song2021denoising}.

\begin{figure}[t]
	\centering
	\newlength{\toyheight}\setlength{\toyheight}{3.15cm}%
	\begin{minipage}{0.95\linewidth}
	\begin{subfigure}[b]{0.227\textwidth}
		\centering
		\includegraphics[height=0.95\toyheight]{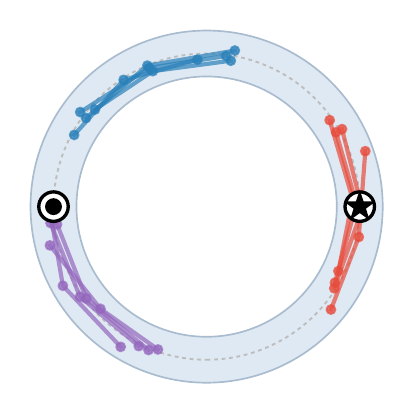}
		\caption{Training Segments}
		\label{fig:toy_a}
	\end{subfigure}\hfill
	\begin{subfigure}[b]{0.227\textwidth}
		\centering
		\includegraphics[height=0.95\toyheight]{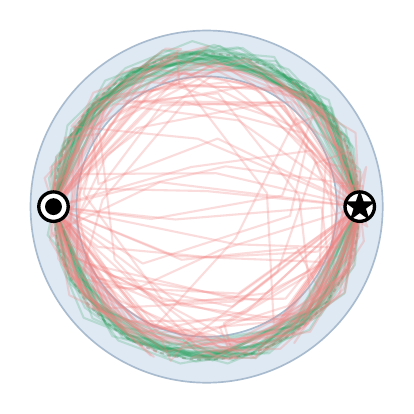}
		\caption{CompDiffuser}
		\label{fig:toy_b}
	\end{subfigure}\hfill
	\begin{subfigure}[b]{0.227\textwidth}
		\centering
		\includegraphics[height=0.95\toyheight]{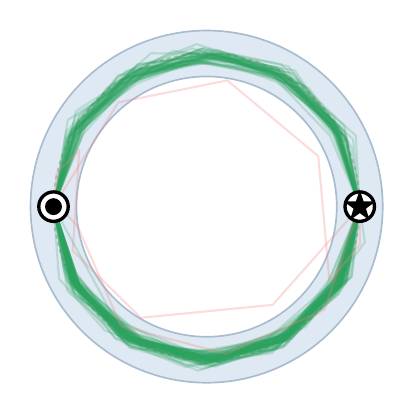}
		\caption{\ours \textbf{(ours)}}
		\label{fig:toy_c}
	\end{subfigure}\hfill
	\begin{subfigure}[b]{0.311\textwidth}
		\centering
		\includegraphics[height=0.95\toyheight]{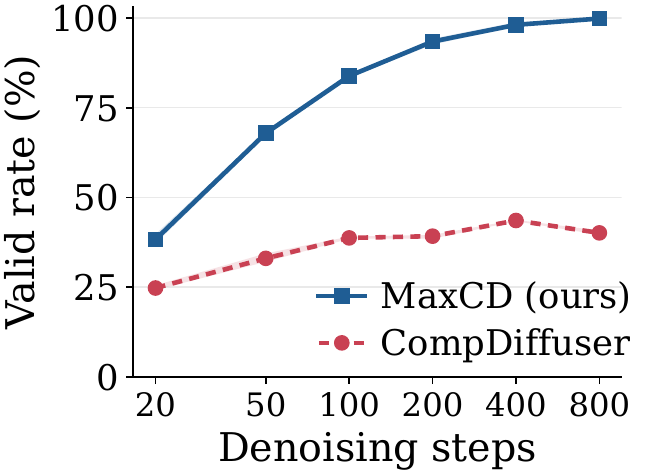}
		\caption{Valid Rate vs.\ Steps}
		\label{fig:toy_d}
	\end{subfigure}
	\end{minipage}
	\caption{\textbf{Toy illustration of persistent mode-averaging.}
	\textbf{(a)}~Training data consists of short trajectory segments, each represented by three positions along a $60^\circ$ circular arc.
	At test time, three overlapping local plans are composed to connect the start \protect\raisebox{-.08cm}{\includegraphics[height=.3cm]{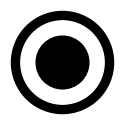}} and goal \protect\raisebox{-.08cm}{\includegraphics[height=.3cm]{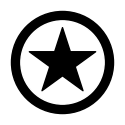}}.
	A trajectory is valid when all its states and segment midpoints lie within the shaded ring.
	\textbf{(b)}~CompDiffuser produces many invalid (\textcolor[HTML]{f28482}{red}) trajectories passing through the interior of the circle, illustrating mode-averaging.
	\textbf{(c)}~\ours{} generates mostly valid (\textcolor[HTML]{2ca25f}{green}) trajectories along the circle using the same trained model and composition rule.
	\textbf{(d)}~As the number of denoising steps increases, the valid rate improves substantially for \ours{} but remains low for CompDiffuser.
	Panels (b) and (c) use $400$ denoising steps.}
	\label{fig:toy}
\end{figure}

\section{Maximal-Noise Compositional Diffusion}
\label{sec:method}
\begin{figure}[t]
    \centering
    \color{black}
    \includegraphics[width=0.95\linewidth]{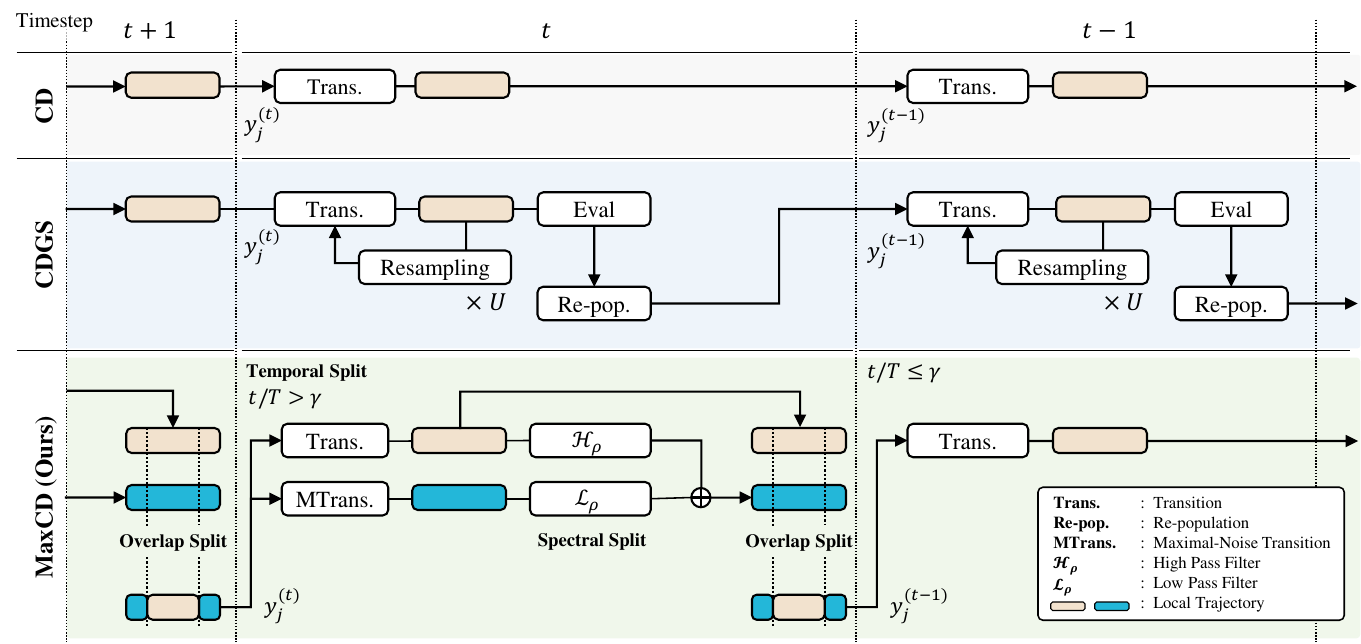}
    \caption{\textbf{Overview of MaxCD, compared with CompDiffuser and CDGS.}
    \textbf{Top:} CompDiffuser applies the original transition at each denoising step.
    \textbf{Middle:} CDGS performs \(U\) resampling iterations before evaluating and repopulating candidate plans.
    \textbf{Bottom:} \ours{} replaces the predicted noise direction with fresh Gaussian noise in the low-frequency components, while retaining the original transition for high-frequency components.
    The update applies to overlap coordinates (cyan) only when \(t/T>\gamma\), with the original transition retained elsewhere and during final refinement.
    }
    \label{fig:process}
\end{figure}

\subsection{Mode-Averaging Problem in Compositional Diffusion}
\label{sec:problem}

When local plan distributions are multimodal, neighboring local plans may be denoised towards incompatible modes.
A local plan conditioned on these neighbors through its overlaps can then have a denoised estimate between the modes, in a low-density region.
The composed plan can therefore be infeasible even when each mode represents feasible local behavior.
In the circular-arc example in \cref{fig:toy_a}, the local diffusion model is trained on short segments along the circle.
At test time, feasible plans connect the start and goal along either the upper or lower half.
However, CompDiffuser often generates trajectories through the interior of the circle in \cref{fig:toy_b}, where they depart from the regions supported by the training data.
Increasing the number of denoising steps does not reliably resolve this problem, as shown in \cref{fig:toy_d}.
We next examine how the sampling transition contributes to the persistence of these mode-averaged states.

\subsection{Persistence of Mode-Averaging Under the Sampling Transition}
\label{sec:analysis}

The predicted noise direction in \cref{eq:ddim} is computed from the current noisy state and reused to construct the next state.
Rearranging the definition of the denoised estimate in \cref{eq:tweedie} makes this dependence explicit:
\begin{align}
\label{eq:noise_residual}
\bs{\epsilon}_\theta(y_j^{(t)},t)
=\frac{y_j^{(t)}-\sqrt{\alpha_t}\,\hat y_{j,0}^{(t)}}{\sqrt{1-\alpha_t}}.
\end{align}
Thus, the noise prediction is the difference between the current noisy state and the scaled denoised estimate, divided by the noise standard deviation.
Substituting \cref{eq:noise_residual} into \cref{eq:ddim} gives
\begin{align}
\label{eq:retained_state}
y_j^{(t-1)}
&=\sqrt{\alpha_{t-1}}\,\hat y_{j,0}^{(t)}
+c_t\bigl(y_j^{(t)}-\sqrt{\alpha_t}\,\hat y_{j,0}^{(t)}\bigr)
+\sigma_t\mathbf{z}\nonumber\\
&=\underbrace{c_t y_j^{(t)}}_{\text{retained state component}}
+\bigl(\sqrt{\alpha_{t-1}}-c_t\sqrt{\alpha_t}\bigr)\hat y_{j,0}^{(t)}
+\sigma_t\mathbf{z},
\end{align}
where $c_t=\sqrt{(1-\alpha_{t-1}-\sigma_t^2)/(1-\alpha_t)}$.
For a fixed denoised estimate, $c_t y_j^{(t)}$ shows that part of the current noisy state is carried into the next state, even when fresh Gaussian noise is added.
Increasing $\sigma_t$ reduces $c_t$, and at the maximal variance $\sigma_t^2=1-\alpha_{t-1}$ this coefficient is zero.
This removes the retained state component, while the denoised estimate still depends on the current plan and its neighbors.

To isolate the effect of the transition on persistence, we consider a local model in which the denoised estimate remains at the midpoint between two incompatible modes.
Let $y^{(t)}$ be a scalar coordinate on an overlap of local plan $y_j^{(t)}$, $\hat y_0^{(t)}$ its corresponding denoised estimate, and $s_t=\sqrt{1-\alpha_t}$.
We place the midpoint at zero for notational simplicity and model the mode-averaged region by
\begin{align}\label{eq:mode-avg}
\hat y_0^{(t)}=0
\quad\text{whenever}\quad |y^{(t)}|\le bs_t,
\qquad b>0.
\end{align}
The estimate is fixed at the midpoint while the coordinate lies in $[-bs_t,bs_t]$, whose width decreases with the noise level.
Its value outside the region is unrestricted.
The same analysis applies to any fixed midpoint after shifting the coordinates, as shown in \cref{app:proof_repeated}.

Let $\epsilon_\theta^{(t)}$ denote the corresponding scalar component of the noise prediction $\bs{\epsilon}_\theta(y_j^{(t)},t)$.
Within the region, \cref{eq:noise_residual,eq:mode-avg} give
\begin{align}
\label{eq:local_noise}
\epsilon_\theta^{(t)}
=\frac{y^{(t)}-\sqrt{\alpha_t}\,\hat y_0^{(t)}}{s_t}
=\frac{y^{(t)}}{s_t}.
\end{align}
Substituting this expression into the scalar coordinate of \cref{eq:ddim} gives
\begin{equation}\label{eq:mode-trans}
y^{(t-1)}
=\sqrt{\alpha_{t-1}}\,\hat y_0^{(t)}
+\sqrt{s_{t-1}^2-\sigma_t^2}\,\epsilon_\theta^{(t)}
+\sigma_t z_t
=\frac{\sqrt{s_{t-1}^{2}-\sigma_t^{2}}}{s_t}\,y^{(t)}
+\sigma_t z_t.
\end{equation}
Here $0\le\sigma_t\le s_{t-1}$ and $z_t\sim\mathcal N(0,1)$ is sampled independently at each transition.
The following proposition compares the probability that a coordinate initially in this region remains inside throughout a sequence of denoising steps.

\begin{restatable}[Probability of remaining in a mode-averaged region]{proposition}{Repeatedprop}\label{prop:repeated}
Consider \cref{eq:mode-trans} under the local model in \cref{eq:mode-avg} over $K=t_{\mathrm{hi}}-t_{\mathrm{lo}}\ge1$ transitions, with $0<\alpha_{t_{\mathrm{hi}}}<\cdots<\alpha_{t_{\mathrm{lo}}}<1$.
Let the standard deviations $\sigma_t$ be deterministic, with $0\le\sigma_t\le s_{t-1}$.
Suppose $y^{(t_{\mathrm{hi}})}\sim\mathcal N(0,s_{t_{\mathrm{hi}}}^{2})$ and the variables $z_t\sim\mathcal N(0,1)$ are mutually independent and independent of $y^{(t_{\mathrm{hi}})}$.
Let $q_b=2\Phi(b)-1$, where $\Phi$ is the standard normal cumulative distribution function.
Then
\begin{align}
\label{eq:survival}
\Pr\!\left(
\begin{array}{c}
|y^{(t)}|\le bs_t\ \text{for all}\\
t_{\mathrm{lo}}\le t<t_{\mathrm{hi}}
\end{array}
\,\middle|\,
|y^{(t_{\mathrm{hi}})}|\le bs_{t_{\mathrm{hi}}}
\right)\ge q_b^K.
\end{align}
Equality holds if and only if $\sigma_t=s_{t-1}$ for every $t_{\mathrm{lo}}<t\le t_{\mathrm{hi}}$.
\end{restatable}
The proof can be found in \cref{app:proof_repeated}.
Under this local model, deterministic DDIM ($\sigma_t=0$) scales both the coordinate and the region width by $s_{t-1}/s_t$, so a coordinate starting inside remains inside.
At maximal variance ($\sigma_t=s_{t-1}$), each transition from inside the region draws $y^{(t-1)}=s_{t-1}z_t$, which stays inside with probability $q_b$.
The probability of remaining inside for all $K$ transitions is therefore $q_b^K$, the minimum in \cref{prop:repeated}.
Retaining the predicted noise direction at any of these transitions gives a larger probability of remaining inside for the entire sequence.
\cref{prop:repeated} bounds only the probability of leaving the mode-averaged region under the local model in \cref{eq:mode-avg}. The mode that the overlap settles on after leaving is determined by the denoiser conditioned on the neighboring local plans, which we examine empirically in \cref{sec:plan_quality} and \cref{app:validity_outcome}.

\subsection{Maximal-Noise Transitions on Overlaps}
\label{sec:method_maxcd}
Motivated by the analysis in \cref{sec:analysis}, we propose \emph{Maximal-Noise Compositional Diffusion} (\ours{}), which applies maximal-noise transitions to the overlaps of local plans.
Setting $\sigma_t=\sqrt{1-\alpha_{t-1}}$ in \cref{eq:ddim} removes the predicted noise direction and gives
\begin{align}
\label{eq:maximal}
\bar y_j^{(t-1)}
=\sqrt{\alpha_{t-1}}\hat y_{j,0}^{(t)}
+\sqrt{1-\alpha_{t-1}}\mathbf{z},
\qquad \mathbf{z}\sim\mathcal N(\mathbf{0},\mathbf{I}).
\end{align}
\par
Subsequent denoising conditioned on neighboring local plans can then move the overlap estimate away from a mode-averaged state towards a supported mode.

\begin{wrapfigure}[13]{r}{0.46\textwidth}
	\vspace{-1.5\baselineskip}
	\centering
	\includegraphics[width=0.90\linewidth]{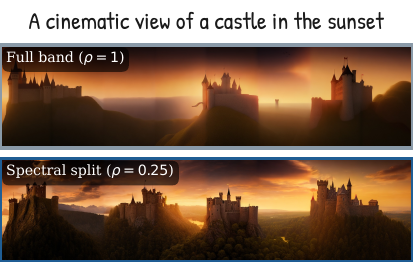}\par
	\vspace{-0.5\baselineskip}
	\caption{\textbf{Effect of the spectral split.} \textbf{Top:} Full-band maximal noise over-smooths the image. \textbf{Bottom:} The spectral split preserves fine details (same prompt and seed).}
	\label{fig:spectral}
\end{wrapfigure}

\paragraph{Preserving fine details.}
The denoised estimate used in \cref{eq:maximal} approximates a posterior mean, in which uncertain fine details can be averaged out.
Repeatedly applying this transition across all frequency components can therefore suppress fine details, as illustrated in \cref{fig:spectral}.
To preserve these details, we apply maximal-noise transitions to low-frequency components, which can revise coarse trajectory geometry, and retain the original transition for high-frequency components.
Let $\mathcal{L}_\rho$ be the orthogonal projection onto normalized frequencies $|f|\le\rho$, and $\mathcal{H}_\rho=I-\mathcal{L}_\rho$.
We apply these projections along the local-plan horizon for each state dimension in planning, and along the spatial dimensions in panorama generation.
The spectral split gives the candidate $\bar y_{j,\rho}^{(t-1)}$:
\begin{equation}
\label{eq:spectral}
\begin{aligned}
\bar y_{j,\rho}^{(t-1)}=\sqrt{\alpha_{t-1}}\,\hat y_{j,0}^{(t)}
&+\sqrt{1-\alpha_{t-1}}\,\mathcal{L}_\rho\mathbf{z}\\
\;&+\mathcal{H}_\rho\!\Bigl(
\sqrt{1-\alpha_{t-1}-\sigma_t^2}\,\bs{\epsilon}_\theta(y_j^{(t)},t)
+\sigma_t\mathbf{z}\Bigr),
\end{aligned}
\end{equation}
where $\sigma_t$ is the noise standard deviation of the original transition.
This candidate retains the denoised estimate and removes the predicted noise direction only from the low-frequency components.
\par\WFclear

\paragraph{Compositional update.}
Neighboring local plans exchange information through their overlaps.
We therefore apply the candidate in \cref{eq:spectral} to the overlap coordinates of interior local plans and retain the original transition elsewhere.
For $y_j^{(t)}\in\mathbb R^{h\times D}$, let $\mathbf{m}_j\in\{0,1\}^h$ be one on the overlaps of an interior local plan and zero elsewhere, where $h$ is the local-plan horizon.
We set $\mathbf{m}_1=\mathbf{m}_M=\mathbf{0}$ to retain the original transition in the start- and goal-conditioned plans.
To reserve the low-noise stages for refinement, we use this update only when $t/T>\gamma$:
\begin{align}
\label{eq:masked}
y_j^{(t-1)}
=\mathbf{m}_j\odot\bar y_{j,\rho}^{(t-1)}
+(1-\mathbf{m}_j)\odot\tilde y_j^{(t-1)},
\end{align}
where $\tilde y_j^{(t-1)}$ is the original transition in \cref{eq:ddim}, evaluated with $\mathbf{z}'\sim\mathcal N(\mathbf{0},\mathbf{I})$ independent of $\mathbf{z}$.
The mask is broadcast across state dimensions.
For $t/T\le\gamma$, all coordinates use the original transition $\tilde y_j^{(t-1)}$.
Diffusion editing methods similarly restrict modifications to selected denoising steps to balance structural preservation and adaptation \citep{hertz2022prompt,kwon2022diffusion,tumanyan2023plug}.
Both candidates reuse the same denoised estimate and noise prediction, so \ours{} requires no retraining or additional denoiser evaluations.
An overview of \ours{} is provided in \cref{fig:process}, and the full procedure is given in \cref{alg:maxcd}.

\begingroup\color{black}
\section{Experiments}
\label{sec:experiments}

In this section, we evaluate \ours{} on long-horizon planning tasks from OGBench \citep{park2025ogbench} and on panoramic image generation.
Specifically, we demonstrate \textbf{(1)} that \ours{} improves the feasibility of composed plans, \textbf{(2)} that it improves planning performance on locomotion and object manipulation tasks, and \textbf{(3)} that the maximal-noise transition also improves consistency in panoramic image generation.
Additional details on the experimental setup are provided in \cref{app:impl_detail}, and further results in \cref{app:add_results}.

\paragraph{Datasets and Environments.}
We consider two categories of long-horizon tasks from OGBench, a benchmark for offline goal-conditioned reinforcement learning.
\textbf{(1) Locomotion:} \texttt{PointMaze}, \texttt{AntMaze}, and \texttt{HumanoidMaze} on the \texttt{Stitch} datasets across \texttt{Medium}, \texttt{Large}, and \texttt{Giant} maze sizes.
\textbf{(2) Object Manipulation:} \texttt{Cube} manipulation (\texttt{Single}, \texttt{Double}, \texttt{Triple}, \texttt{Quadruple}) on the \texttt{Play} datasets, and \texttt{AntSoccer} (\texttt{Arena}, \texttt{Medium}) on the \texttt{Stitch} datasets.
The \texttt{Stitch} datasets contain local trajectory segments that cover only parts of the evaluation tasks.
Solving these tasks requires composing multiple segments into a long-horizon plan that connects the start and goal.
The \texttt{Play} datasets contain unstructured object interactions.
For panorama generation, we compose $17$ overlapping $512\times512$ windows of Stable Diffusion~2.0 \citep{rombach2022high} into $512\times4608$ panoramas with $50\%$ overlap, following the protocol of \citet{mishra2026compositional}.

\paragraph{Baselines.}
We compare with offline goal-conditioned RL methods: goal-conditioned behavioral cloning (GCBC) \citep{lynch2020learning}, goal-conditioned implicit V-learning (GCIVL) and Q-learning (GCIQL) \citep{kostrikov2022offline}, Quasimetric RL (QRL) \citep{wang2023optimal}, Contrastive RL (CRL) \citep{eysenbach2022contrastive}, and Hierarchical implicit Q-learning (HIQL) \citep{park2023hiql}.
We also include compositional diffusion planners: Generative Skill Chaining (GSC) \citep{mishra2023generative}, CompDiffuser (CD) \citep{luo2025generative}, CDGS \citep{mishra2026compositional}, and ECD \citep{sun2026energy}.
For each environment, CD, CDGS, ECD, and \ours{} use the same pretrained local planners and low-level controllers.
We use a single default configuration for \ours{} across OGBench and panorama generation, with noise-level threshold $\gamma=0.2$ and spectral bandwidth $\rho=0.25$.
Sampling and replanning settings are provided in \cref{app:baselines}.
For panorama generation, we compare with GSC, SyncDiffusion \citep{lee2023syncdiffusion}, CDGS, and ECD.
A comparison with RCD \citep{lee2026refining}, a training-free guidance method, is provided in \cref{app:rcd}.
The image-domain analogue of GSC is MultiDiffusion \citep{bartal2023multidiffusion}, which averages predictions in overlapping regions.
SyncDiffusion uses LPIPS-based perceptual guidance to encourage consistency between windows.

\color{black}
\subsection{Plan Feasibility Analysis}
\label{sec:plan_quality}

\begin{wrapfigure}{r}{8.4cm}
	\vspace{-0.5cm}
	\centering
	\color{black}
	\includegraphics[width=\linewidth]{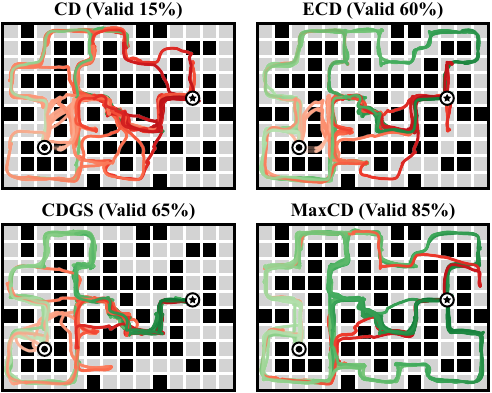}
	\caption{\textbf{Plan quality on \texttt{AntMaze-Giant-Stitch}.} Each panel shows $20$ plans for Task~4. \textbf{Top:} CD and ECD. \textbf{Bottom:} CDGS and \ours{}. \textcolor[HTML]{f28482}{Red} plans pass through walls, while \textcolor[HTML]{2ca25f}{green} plans are valid. Percentages give valid rates. All five tasks are shown in \cref{app:plan_quality_viz}.}
	\label{fig:plan_quality}
	\vspace{-0.3cm}
\end{wrapfigure}

We first assess whether \ours{} improves the feasibility of plans generated by CompDiffuser.
We sample $20$ plans for each of the $5$ test-time tasks in \texttt{AntMaze-Giant-Stitch} and measure the \emph{valid plan rate}, the fraction of plans that do not pass through maze walls.
In \cref{fig:plan_quality}, we compare CD, ECD, CDGS, and \ours{} on Task~4 using the same pretrained local model and start and goal conditions.
CompDiffuser produces many infeasible plans that pass through maze walls, while \ours{} generates more valid plans that follow the maze corridors.
ECD and CDGS improve validity on this task, although some plans still cross walls.
Across the $5$ tasks, \ours{} increases the mean valid plan rate from $36\%$ to $86\%$.
Additional AntMaze and PointMaze comparisons are provided in \cref{app:plan_quality_viz}.

\WFclear

\color{black}
\subsection{Enhancing Long-Horizon Planning Performance}
\label{sec:main_results}

\begin{table}[t]
	\centering
	\color{black}
	\caption{\textbf{Quantitative results on OGBench locomotion tasks.} We report success rates as mean $\pm$ standard deviation. Our evaluations use $5$ seeds, with $20$ episodes per task across $5$ tasks. Sources of baseline results are provided in Appendix~\ref{app:baseline_sources}.}
	\label{tab:locomotion}
	\vspace{-2mm}
	\resizebox{\textwidth}{!}{%
		\footnotesize
		\setlength{\tabcolsep}{4.5pt}
		\begin{tabular}{lll lllllllllll}
			\toprule
			\textbf{Env} & \textbf{Type} & \textbf{Size} & \textbf{GCBC} & \textbf{GCIVL} & \textbf{GCIQL} & \textbf{QRL} & \textbf{CRL} & \textbf{HIQL} & \textbf{GSC} & \textbf{CD} & \textbf{CDGS} & \textbf{ECD} & \textbf{\ours} \\
			\midrule
			\multirow[c]{3}{*}{\texttt{pointmaze}} & \multirow[c]{3}{*}{\texttt{stitch}}
			 & \texttt{Medium} & \valstd{23}{18} & \valstd{70}{14} & \valstd{21}{9} & \valstd{80}{12} & \valstd{0}{1} & \valstd{74}{6} & \valstd{\mathbf{100}}{0} & \valstd{\mathbf{100}}{0} & \valstd{\mathbf{100}}{0} & \valstd{\mathbf{100}}{0} & \valstd{\mathbf{100}}{0} \\
			 & & \texttt{Large} & \valstd{7}{5} & \valstd{12}{6} & \valstd{31}{2} & \valstd{84}{15} & \valstd{0}{0} & \valstd{13}{6} & \valstd{\mathbf{100}}{0} & \valstd{\mathbf{100}}{0} & \valstd{\mathbf{100}}{0} & \valstd{\mathbf{100}}{0} & \valstd{\mathbf{100}}{0} \\
			 & & \texttt{Giant} & \valstd{0}{0} & \valstd{0}{0} & \valstd{0}{0} & \valstd{50}{8} & \valstd{0}{0} & \valstd{0}{0} & \valstd{28}{3} & \valstd{69}{3} & \valstd{74}{3} & \valstd{81}{2} & \valstd{\mathbf{94}}{2} \\
			\midrule
			\multirow[c]{3}{*}{\texttt{antmaze}} & \multirow[c]{3}{*}{\texttt{stitch}}
			 & \texttt{Medium} & \valstd{45}{11} & \valstd{44}{6} & \valstd{29}{6} & \valstd{59}{7} & \valstd{53}{6} & \valstd{94}{1} & \valstd{96}{2} & \valstd{91}{2} & \valstd{93}{3} & \valstd{\mathbf{97}}{2} & \valstd{\mathbf{97}}{2} \\
			 & & \texttt{Large} & \valstd{3}{3} & \valstd{18}{2} & \valstd{7}{2} & \valstd{18}{2} & \valstd{11}{2} & \valstd{67}{5} & \valstd{70}{2} & \valstd{\mathbf{89}}{2} & \valstd{63}{4} & \valstd{85}{2} & \valstd{87}{2} \\
			 & & \texttt{Giant} & \valstd{0}{0} & \valstd{0}{0} & \valstd{0}{0} & \valstd{0}{0} & \valstd{0}{0} & \valstd{21}{2} & \valstd{25}{2} & \valstd{67}{3} & \valstd{83}{3} & \valstd{81}{2} & \valstd{\mathbf{88}}{2} \\
			\midrule
			\multirow[c]{3}{*}{\makecell{\texttt{humanoid}\\\texttt{maze}}} & \multirow[c]{3}{*}{\texttt{stitch}}
			 & \texttt{Medium} & \valstd{29}{5} & \valstd{12}{2} & \valstd{12}{3} & \valstd{18}{2} & \valstd{71}{3} & \valstd{\mathbf{96}}{4} & \valstd{92}{1} & \valstd{92}{2} & \valstd{90}{2} & \valstd{89}{2} & \valstd{94}{2} \\
			 & & \texttt{Large} & \valstd{6}{3} & \valstd{1}{1} & \valstd{0}{0} & \valstd{3}{1} & \valstd{6}{1} & \valstd{31}{3} & \valstd{68}{3} & \valstd{74}{3} & \valstd{63}{4} & \valstd{76}{2} & \valstd{\mathbf{80}}{3} \\
			 & & \texttt{Giant} & \valstd{0}{0} & \valstd{0}{0} & \valstd{0}{0} & \valstd{0}{0} & \valstd{0}{0} & \valstd{12}{2} & \valstd{8}{1} & \valstd{44}{4} & \valstd{35}{4} & \valstd{50}{3} & \valstd{\mathbf{71}}{2} \\
			\bottomrule
		\end{tabular}%
	}

	\vspace{3mm}
	\color{black}
	\caption{\textbf{Quantitative results on OGBench object manipulation tasks.} We report success rates as mean $\pm$ standard deviation. Our evaluations use $5$ seeds, with $20$ episodes per task across $5$ tasks.}
	\label{tab:manipulation}
	\vspace{-2mm}
	\resizebox{\textwidth}{!}{%
		\footnotesize
		\setlength{\tabcolsep}{4.5pt}
		\begin{tabular}{lll lllllllllll}
			\toprule
			\textbf{Env} & \textbf{Type} & \textbf{Size} & \textbf{GCBC} & \textbf{GCIVL} & \textbf{GCIQL} & \textbf{QRL} & \textbf{CRL} & \textbf{HIQL} & \textbf{GSC} & \textbf{CD} & \textbf{CDGS} & \textbf{ECD} & \textbf{\ours} \\
			\midrule
			\multirow[c]{4}{*}{\texttt{cube}} & \multirow[c]{4}{*}{\texttt{play}}
			 & \texttt{Single} & \valstd{50}{8} & \valstd{88}{5} & \valstd{93}{4} & \valstd{35}{7} & \valstd{78}{5} & \valstd{52}{9} & \valstd{\mathbf{100}}{0} & \valstd{\mathbf{100}}{0} & \valstd{\mathbf{100}}{0} & \valstd{\mathbf{100}}{0} & \valstd{\mathbf{100}}{0} \\
			 & & \texttt{Double} & \valstd{2}{1} & \valstd{56}{5} & \valstd{62}{6} & \valstd{2}{1} & \valstd{23}{4} & \valstd{12}{4} & \valstd{70}{4} & \valstd{75}{3} & \valstd{78}{4} & \valstd{82}{3} & \valstd{\mathbf{91}}{4} \\
			 & & \texttt{Triple} & \valstd{2}{1} & \valstd{1}{1} & \valstd{3}{1} & \valstd{0}{0} & \valstd{4}{2} & \valstd{4}{2} & \valstd{45}{4} & \valstd{51}{4} & \valstd{60}{4} & \valstd{58}{4} & \valstd{\mathbf{64}}{3} \\
			 & & \texttt{Quadruple} & \valstd{0}{0} & \valstd{0}{0} & \valstd{0}{0} & \valstd{0}{0} & \valstd{0}{0} & \valstd{0}{0} & \valstd{30}{4} & \valstd{48}{4} & \valstd{51}{4} & \valstd{52}{3} & \valstd{\mathbf{57}}{3} \\
			\midrule
			\multirow[c]{2}{*}{\texttt{antsoccer}} & \multirow[c]{2}{*}{\texttt{stitch}}
			 & \texttt{Arena} & \valstd{34}{4} & \valstd{21}{3} & \valstd{5}{2} & \valstd{2}{1} & \valstd{2}{1} & \valstd{23}{2} & \valstd{65}{2} & \valstd{69}{3} & \valstd{61}{3} & \valstd{66}{2} & \valstd{\mathbf{75}}{2} \\
			 & & \texttt{Medium} & \valstd{2}{1} & \valstd{1}{0} & \valstd{0}{0} & \valstd{0}{0} & \valstd{0}{0} & \valstd{8}{2} & \valstd{12}{2} & \valstd{17}{3} & \valstd{11}{2} & \valstd{18}{2} & \valstd{\mathbf{20}}{2} \\
			\bottomrule
		\end{tabular}%
	}
	\vspace{-0.2cm}
\end{table}

\paragraph{Locomotion.}
\label{sec:locomotion_results}
\cref{tab:locomotion} reports success rates on \texttt{PointMaze-Stitch}, \texttt{AntMaze-Stitch}, and \texttt{HumanoidMaze-Stitch}, where the compositional planners generate trajectories in the 2D $x$-$y$ position space.
Following \citet{luo2025generative}, \texttt{PointMaze} plans are executed with a PD controller, while \texttt{AntMaze} and \texttt{HumanoidMaze} plans use learned inverse dynamics models.
\ours{} achieves the highest success rates on the most challenging \texttt{Giant} tasks across all three environments, where successful planning requires composing many short local plans.
Together with the feasibility results in \cref{sec:plan_quality}, these results show that maximal-noise transitions improve long-horizon planning with the same pretrained local models.

\paragraph{Object Manipulation.}
\label{sec:manipulation_results}
\cref{tab:manipulation} reports success rates on \texttt{Cube} and \texttt{AntSoccer}.
\texttt{Cube} tasks require arranging one to four cubes through pick-and-place sequences, with longer planning horizons as the number of cubes increases.
The planner operates on the full state, including robot arm joint positions and cube poses, and the plans are executed with goal-conditioned Diffusion Q-Learning (DQL) policies \citep{wang2023diffusion}.
In \texttt{AntSoccer}, the ant must reach the ball and then dribble it to the goal.
Following \citet{luo2025generative}, we use a 17D planner that includes the $x$-$y$ positions of the ant and ball and the joint positions of the ant, with a learned inverse dynamics model for execution.
Offline goal-conditioned RL methods struggle on \texttt{Triple} and \texttt{Quadruple}, while compositional planners achieve higher success rates by combining short local plans.
\ours{} achieves the highest success rates across both environments, improving on CompDiffuser on all multi-cube tasks and both \texttt{AntSoccer} layouts.
These results show that maximal-noise transitions also improve planning for tasks that require coordinated robot and object motion.

\color{black}
\subsection{Panoramic Image Generation}
\label{sec:panorama_results}

\begin{figure}[!t]
	\centering
\begin{minipage}{\linewidth}
	\centering
	\color{black}
	\captionof{table}{\textbf{Quantitative results on panoramic image generation.} Results are reported as mean $\pm$ standard deviation. Evaluation details are given in \cref{app:pano_metrics}.}
	\label{tab:pano}
	\vspace{-2mm}
	\small
	\setlength{\tabcolsep}{6pt}
	\renewcommand{\arraystretch}{1.15}
	\begin{tabular*}{\linewidth}{@{\extracolsep{\fill}}lccccc@{}}
		\toprule
		\textbf{Metric} & \textbf{GSC} & \textbf{SyncDiffusion} & \textbf{CDGS} & \textbf{ECD} & \textbf{\ours} \\
		\midrule
		Intra-LPIPS $\downarrow$ & \textcolor{black}{\valstd{0.70}{0.06}} & \textcolor{black}{\valstd{0.61}{0.06}} & \textcolor{black}{\valstd{0.65}{0.05}} & \textcolor{black}{\valstd{0.69}{0.08}} & \textcolor{black}{\valstd{\mathbf{0.57}}{0.06}} \\
		Intra-Style-L $\downarrow$ & \textcolor{black}{\valstd{3.98}{3.44}} & \textcolor{black}{\valstd{2.46}{2.49}} & \textcolor{black}{\valstd{\mathbf{1.72}}{1.32}} & \textcolor{black}{\valstd{3.06}{2.71}} & \textcolor{black}{\valstd{2.56}{2.35}} \\
		CLIP-S $\uparrow$ & \textcolor{black}{\valstd{32.47}{1.85}} & \textcolor{black}{\valstd{32.36}{2.02}} & \textcolor{black}{\valstd{32.88}{2.06}} & \textcolor{black}{\valstd{32.22}{1.80}} & \textcolor{black}{\valstd{\mathbf{32.92}}{2.24}} \\
		\midrule
		Time (s) $\downarrow$ & \valstd{\mathbf{33.30}}{0.30} & \valstd{84.30}{0.20} & \valstd{3014.90}{0.90} & \valstd{33.80}{0.30} & \valstd{33.40}{0.20} \\
		\bottomrule
	\end{tabular*}
\end{minipage}
	\par\vspace{3mm}
	\includegraphics[width=\linewidth]{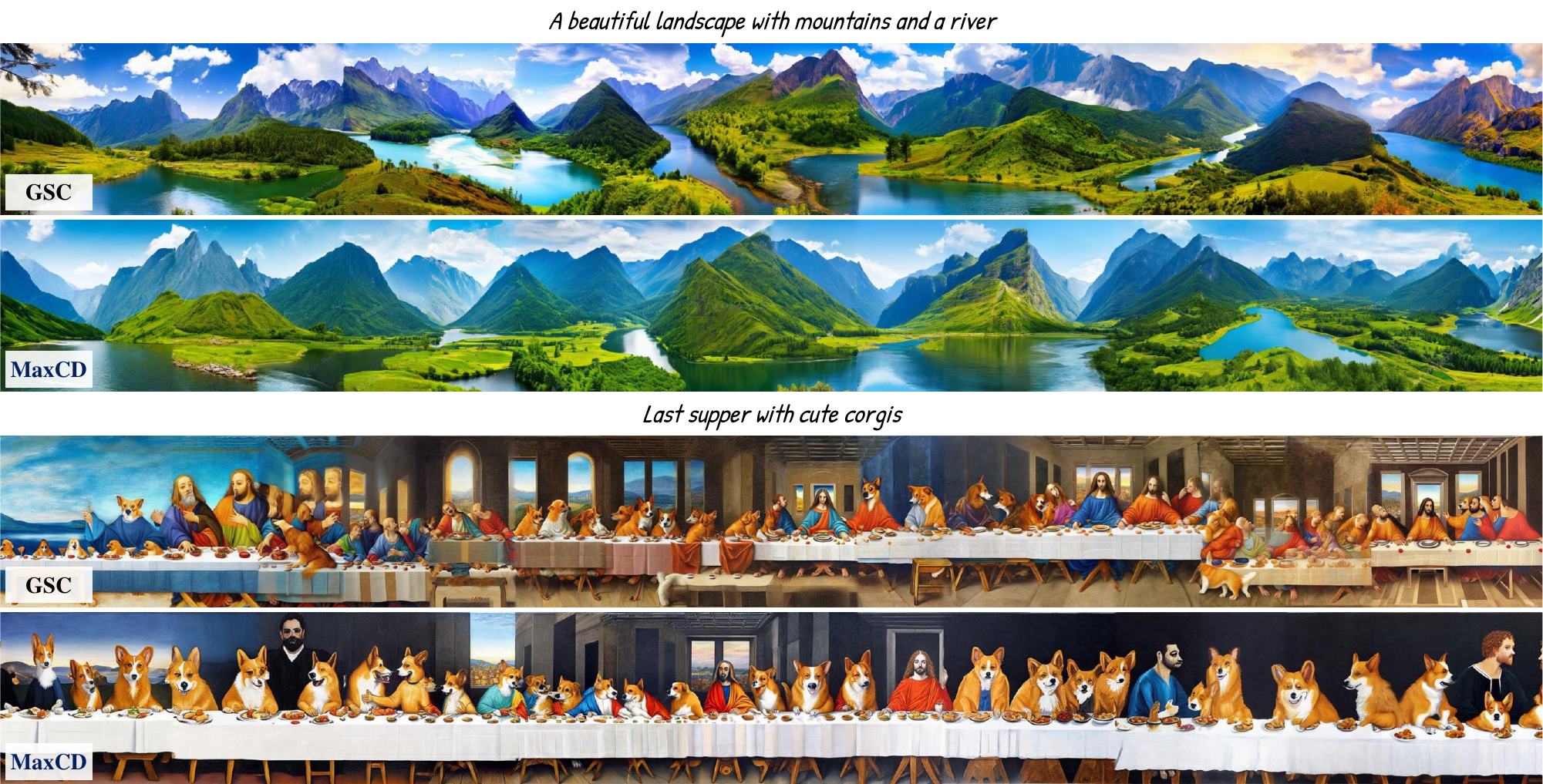}
	\vspace{-3mm}
	\caption{\textbf{Panoramic image generation.} Qualitative examples from GSC and \ours{} on landscape and corgi prompts. Additional comparisons are provided in \cref{fig:pano_app}.}
	\label{fig:pano}
\end{figure}

We further evaluate \ours{} on panoramic image generation by composing overlapping windows of a pretrained image diffusion model \citep{bartal2023multidiffusion,zhang2023diffcollage}.
We apply \ours{} to GSC with the spatial-frequency spectral split described in \cref{sec:method_maxcd}.
\cref{tab:pano} compares GSC, SyncDiffusion, CDGS, ECD, and \ours{} on visual consistency, prompt alignment, and generation time.
Following \citet{lee2023syncdiffusion} and \citet{mishra2026compositional}, Intra-LPIPS and Intra-Style-L measure perceptual and style consistency between non-overlapping crops, while CLIP-S measures alignment with the text prompt.
\ours{} improves all three quality metrics over GSC with nearly the same generation time, without additional denoiser evaluations.
Compared with CDGS, it achieves lower Intra-LPIPS and higher CLIP-S.
CDGS achieves the lowest Intra-Style-L but requires approximately $90\times$ the generation time of \ours{}.
In the landscape example in \cref{fig:pano}, applying maximal-noise transitions produces a more coherent visual style across distant windows.
For the corgi prompt, GSC generates groups of people in several regions, while \ours{} depicts corgis more consistently across the panorama.
Additional visualizations are provided in \cref{fig:pano_app}.

\color{black}
\subsection{Effect of the Spectral Split}
\label{sec:ablation}

\begin{wraptable}{r}{6.2cm}
	\vspace{-0.35cm}
	\centering
	\color{black}
	\caption{\textbf{Ablation on the spectral split.} Success rates on \texttt{AntMaze-Stitch}.}
	\label{tab:ablation_spectral}
	\vspace{-2mm}
	\footnotesize
	\setlength{\tabcolsep}{3pt}
	\renewcommand{\arraystretch}{1.0}
	\begin{tabular*}{\linewidth}{@{\extracolsep{\fill}}llccc@{}}
		\toprule
		\textbf{Size} & \textbf{Dim.} & \textbf{CD} & \makecell{\textbf{\ours}\\\textbf{w/o split}} & \textbf{\ours} \\
		\midrule
		\multirow[c]{3}{*}{\texttt{Large}} & 2D & \valstd{\mathbf{89}}{2} & \valstd{86}{2} & \valstd{87}{2} \\
		 & 15D & \valstd{63}{4} & \valstd{65}{5} & \valstd{\mathbf{77}}{3} \\
		 & 29D & \valstd{65}{5} & \valstd{66}{5} & \valstd{\mathbf{71}}{4} \\
		\midrule
		\multirow[c]{3}{*}{\texttt{Giant}} & 2D & \valstd{67}{3} & \valstd{83}{2} & \valstd{\mathbf{88}}{2} \\
		 & 15D & \valstd{40}{3} & \valstd{38}{4} & \valstd{\mathbf{61}}{4} \\
		 & 29D & \valstd{25}{3} & \valstd{27}{4} & \valstd{\mathbf{45}}{3} \\
		\bottomrule
	\end{tabular*}
	\vspace{-0.3cm}
\end{wraptable}

\cref{tab:ablation_spectral} isolates the effect of the spectral split using the 2D, 15D, and 29D planners of \citet{luo2025generative}, with the pretrained planner and all other sampling settings fixed within each comparison.
Without the split, the 15D and 29D planners achieve success rates close to CD.
Adding the split raises success rates on the \texttt{Giant} maze from $38\%$ to $61\%$ for the 15D planner and from $27\%$ to $45\%$ for the 29D planner, compared with a smaller change from $83\%$ to $88\%$ for the 2D planner.
These results support preserving high-frequency information when revising the composed plan through maximal-noise transitions.
The same motivation is illustrated in \cref{fig:spectral}, where the split preserves fine details in panoramas that are over-smoothed by full-band transitions.
Additional ablations and a planning-time comparison are provided in \cref{app:add_ablation,app:planning_time}, and \cref{app:noise_level} varies the noise level of the transition between the base sampler and the maximal value.

\WFclear
\endgroup

\begingroup\color{black}
\section{Related Work}
\label{sec:related}

\paragraph{Planning with Diffusion Models.}
Diffusion planners model distributions over trajectories from offline data.
Diffuser \citep{janner2022planning} guides trajectory sampling with a learned value function, while Decision Diffuser \citep{ajay2023is} conditions on returns and constraints through classifier-free guidance.
AdaptDiffuser \citep{liang2023adaptdiffuser} improves the planner by fine-tuning on generated trajectories.
LoMAP \citep{lee2025local} improves plan feasibility by projecting intermediate samples onto local approximations of the data manifold.
Monte Carlo Tree Diffusion (MCTD) \citep{yoon2025monte} combines diffusion planning with Monte Carlo tree search to evaluate and refine partially denoised plans.
Hierarchical Diffuser \citep{chen2024simple} uses a high-level diffusion planner to propose subgoals and a low-level diffusion planner to generate short-horizon trajectories between them.
To extend the training horizon, SCoTS \citep{lee2025scots} constructs longer trajectories by stitching short segments and trains a planner on the resulting dataset. 

\paragraph{Compositional Planning.}
GSC \citep{mishra2023generative} extends the planning horizon at inference time through skill score composition, while CompDiffuser \citep{luo2025generative} conditions local plans on the noisy overlaps of their neighbors.
To address mode-averaging, CDGS \citep{mishra2026compositional} introduces population-based search with resampling and pruning.
ECD \citep{sun2026energy} derives a correction from a global energy built from local bridge potentials.
RCD \citep{lee2026refining} guides compositional sampling with the gradient of a self-reconstruction error of the pretrained model and an overlap consistency term. A comparison on panorama generation and on high-dimensional state planners is provided in \cref{app:rcd}.
\ours{} investigates how the retained noise direction affects the persistence of mode-averaging and changes the transition on overlaps without retraining or additional denoiser evaluations.
\ours{} shares with StochSync \citep{yeo2025stochsync} the idea of sampling with maximum stochasticity, which StochSync applies to every coordinate at every step to synchronize views in image generation, together with multi-step clean predictions that require additional denoiser evaluations. \ours{} applies it only to the overlaps of local plans, to low-frequency components, and at high noise levels, and analyzes why it resolves persistent mode-averaging in compositional planning.
An extended discussion, including compositional image generation and stochastic sampling, is provided in \cref{app:ext_related}.
\endgroup

\section{Conclusion}
\label{sec:conclusion}

We presented Maximal-Noise Compositional Diffusion (\ours), a training-free method that addresses persistent mode-averaging in compositional diffusion planning.
Our analysis shows that retaining the predicted noise direction can increase the probability of remaining in a mode-averaged region across denoising steps.
\ours{} applies maximal-noise transitions to low-frequency components on overlaps and retains the original transition on high-frequency components to preserve fine details, without additional denoiser evaluations.
Experiments on OGBench demonstrate improved plan feasibility in maze navigation and higher success rates on challenging locomotion and object manipulation tasks, with substantial gains on the \texttt{Giant} mazes.
The same transition improves visual consistency and prompt alignment in panorama generation with nearly the same generation time as the base sampler. We discuss limitations and future directions in Appendix~\ref{app:limitation}.

\clearpage
\begingroup\color{black}
\subsection*{AI Use Statement}
We used generative AI tools to assist with the initial setup of experimental environments, implementing and debugging code, and reviewing and editing proofs.
We also used these tools for manuscript drafting and editing and schematic figure design.
The authors take responsibility for the final text, mathematical claims, code, figures, and reported results.

\subsection*{Reproducibility Statement}
The full sampling procedure is given in \cref{alg:maxcd}, and the proof of \cref{prop:repeated} is provided in \cref{app:proof_repeated}.
Details of the datasets, pretrained models, low-level controllers, hyperparameters, and evaluation protocols for planning and panorama generation are provided in \cref{app:impl_detail}.
Sources of baseline results are listed in \cref{app:baseline_sources}.
The supplementary material includes the sampler implementation, code for the planning and panorama experiments, evaluation scripts, and reproduction instructions.

\subsection*{Ethics Statement}
This work aims to advance machine learning by improving the reliability of compositional diffusion planning.
We do not identify direct negative societal impacts that require specific discussion.
We encourage practitioners to assess safety and reliability before deploying these planners in real-world applications.
\endgroup

\subsubsection*{Acknowledgments}
This work was supported by the Institute of Information \& Communications Technology Planning \& Evaluation (IITP) grant funded by the Korean government (MSIT) (No.~IITP-2026-RS-2023-00255968, Artificial Intelligence Convergence Innovation Human Resources Development), the National Research Foundation of Korea (NRF) grant funded by the Korean government (MSIT) (No.~RS-2026-2549120), and the Ajou University research fund.
\clearpage

\bibliography{iclr2027_conference}

\begin{thebibliography}{48}
\providecommand{\natexlab}[1]{#1}
\providecommand{\url}[1]{\texttt{#1}}
\expandafter\ifx\csname urlstyle\endcsname\relax
  \providecommand{\doi}[1]{doi: #1}\else
  \providecommand{\doi}{doi: \begingroup \urlstyle{rm}\Url}\fi

\bibitem[Ajay et~al.(2023)Ajay, Du, Gupta, Tenenbaum, Jaakkola, and Agrawal]{ajay2023is}
Anurag Ajay, Yilun Du, Abhi Gupta, Joshua~B. Tenenbaum, Tommi~S. Jaakkola, and Pulkit Agrawal.
\newblock Is conditional generative modeling all you need for decision making?
\newblock In \emph{International Conference on Learning Representations (ICLR)}, 2023.

\bibitem[Bar-Tal et~al.(2023)Bar-Tal, Yariv, Lipman, and Dekel]{bartal2023multidiffusion}
Omer Bar-Tal, Lior Yariv, Yaron Lipman, and Tali Dekel.
\newblock Multidiffusion: Fusing diffusion paths for controlled image generation.
\newblock In \emph{International Conference on Machine Learning (ICML)}, 2023.

\bibitem[Chen et~al.(2024)Chen, Deng, Kawaguchi, Gulcehre, and Ahn]{chen2024simple}
Chang Chen, Fei Deng, Kenji Kawaguchi, Caglar Gulcehre, and Sungjin Ahn.
\newblock Simple hierarchical planning with diffusion.
\newblock \emph{arXiv preprint arXiv:2401.02644}, 2024.

\bibitem[Chen et~al.(2026)Chen, Hamed, Baek, Kang, Noh, Bengio, and Ahn]{chen2025extendable}
Chang Chen, Hany Hamed, Doojin Baek, Taegu Kang, Samyeul Noh, Yoshua Bengio, and Sungjin Ahn.
\newblock Extendable planning via multiscale diffusion.
\newblock In \emph{Proceedings of the AAAI Conference on Artificial Intelligence}, 2026.

\bibitem[Chung et~al.(2023)Chung, Kim, Mccann, Klasky, and Ye]{chung2023diffusion}
Hyungjin Chung, Jeongsol Kim, Michael~T Mccann, Marc~L Klasky, and Jong~Chul Ye.
\newblock Diffusion posterior sampling for general noisy inverse problems.
\newblock In \emph{International Conference on Learning Representations (ICLR)}, 2023.

\bibitem[Du et~al.(2020)Du, Li, and Mordatch]{du2020compositional}
Yilun Du, Shuang Li, and Igor Mordatch.
\newblock Compositional visual generation with energy based models.
\newblock In \emph{Advances in Neural Information Processing Systems (NeurIPS)}, 2020.

\bibitem[Du et~al.(2023)Du, Durkan, Strudel, Tenenbaum, Dieleman, Fergus, Sohl-Dickstein, Doucet, and Grathwohl]{du2023reduce}
Yilun Du, Conor Durkan, Robin Strudel, Joshua~B Tenenbaum, Sander Dieleman, Rob Fergus, Jascha Sohl-Dickstein, Arnaud Doucet, and Will~Sussman Grathwohl.
\newblock Reduce, reuse, recycle: Compositional generation with energy-based diffusion models and mcmc.
\newblock In \emph{International Conference on Machine Learning (ICML)}, 2023.

\bibitem[Eysenbach et~al.(2022)Eysenbach, Zhang, Levine, and Salakhutdinov]{eysenbach2022contrastive}
Benjamin Eysenbach, Tianjun Zhang, Sergey Levine, and Russ~R Salakhutdinov.
\newblock Contrastive learning as goal-conditioned reinforcement learning.
\newblock In \emph{Advances in Neural Information Processing Systems (NeurIPS)}, 2022.

\bibitem[Gatys et~al.(2016)Gatys, Ecker, and Bethge]{gatys2016image}
Leon~A Gatys, Alexander~S Ecker, and Matthias Bethge.
\newblock Image style transfer using convolutional neural networks.
\newblock In \emph{IEEE Conference on Computer Vision and Pattern Recognition (CVPR)}, 2016.

\bibitem[Hertz et~al.(2023)Hertz, Mokady, Tenenbaum, Aberman, Pritch, and Cohen-Or]{hertz2022prompt}
Amir Hertz, Ron Mokady, Jay Tenenbaum, Kfir Aberman, Yael Pritch, and Daniel Cohen-Or.
\newblock Prompt-to-prompt image editing with cross attention control.
\newblock In \emph{International Conference on Learning Representations (ICLR)}, 2023.

\bibitem[Hessel et~al.(2021)Hessel, Holtzman, Forbes, Le~Bras, and Choi]{hessel2021clipscore}
Jack Hessel, Ari Holtzman, Maxwell Forbes, Ronan Le~Bras, and Yejin Choi.
\newblock Clipscore: A reference-free evaluation metric for image captioning.
\newblock In \emph{Proceedings of the 2021 conference on empirical methods in natural language processing}, pp.\  7514--7528, 2021.

\bibitem[Ho et~al.(2020)Ho, Jain, and Abbeel]{ho2020denoising}
Jonathan Ho, Ajay Jain, and Pieter Abbeel.
\newblock Denoising diffusion probabilistic models.
\newblock In \emph{Advances in Neural Information Processing Systems (NeurIPS)}, 2020.

\bibitem[Janner et~al.(2022)Janner, Du, Tenenbaum, and Levine]{janner2022planning}
Michael Janner, Yilun Du, Joshua~B Tenenbaum, and Sergey Levine.
\newblock Planning with diffusion for flexible behavior synthesis.
\newblock In \emph{International Conference on Machine Learning (ICML)}, 2022.

\bibitem[Karras et~al.(2022)Karras, Aittala, Aila, and Laine]{karras2022elucidating}
Tero Karras, Miika Aittala, Timo Aila, and Samuli Laine.
\newblock Elucidating the design space of diffusion-based generative models.
\newblock In \emph{Advances in Neural Information Processing Systems (NeurIPS)}, 2022.

\bibitem[Kim et~al.(2024)Kim, Koo, Yeo, and Sung]{kim2024synctweedies}
Jaihoon Kim, Juil Koo, Kyeongmin Yeo, and Minhyuk Sung.
\newblock Synctweedies: A general generative framework based on synchronized diffusions.
\newblock In \emph{Advances in Neural Information Processing Systems (NeurIPS)}, 2024.

\bibitem[Kostrikov et~al.(2022)Kostrikov, Nair, and Levine]{kostrikov2022offline}
Ilya Kostrikov, Ashvin Nair, and Sergey Levine.
\newblock Offline reinforcement learning with implicit q-learning.
\newblock In \emph{International Conference on Learning Representations (ICLR)}, 2022.

\bibitem[Kwon et~al.(2023)Kwon, Jeong, and Uh]{kwon2022diffusion}
Mingi Kwon, Jaeseok Jeong, and Youngjung Uh.
\newblock Diffusion models already have a semantic latent space.
\newblock In \emph{International Conference on Learning Representations (ICLR)}, 2023.

\bibitem[Lee \& Choi(2025{\natexlab{a}})Lee and Choi]{lee2025local}
Kyowoon Lee and Jaesik Choi.
\newblock Local manifold approximation and projection for manifold-aware diffusion planning.
\newblock In \emph{International Conference on Machine Learning (ICML)}, 2025{\natexlab{a}}.

\bibitem[Lee \& Choi(2025{\natexlab{b}})Lee and Choi]{lee2025scots}
Kyowoon Lee and Jaesik Choi.
\newblock State-covering trajectory stitching for diffusion planners.
\newblock In \emph{Advances in Neural Information Processing Systems (NeurIPS)}, 2025{\natexlab{b}}.

\bibitem[Lee et~al.(2023{\natexlab{a}})Lee, Kim, and Choi]{lee2023adaptive}
Kyowoon Lee, Seongun Kim, and Jaesik Choi.
\newblock Adaptive and explainable deployment of navigation skills via hierarchical deep reinforcement learning.
\newblock In \emph{2023 IEEE International Conference on Robotics and Automation (ICRA)}, pp.\  1673--1679, 2023{\natexlab{a}}.

\bibitem[Lee et~al.(2023{\natexlab{b}})Lee, Kim, and Choi]{lee2023refining}
Kyowoon Lee, Seongun Kim, and Jaesik Choi.
\newblock Refining diffusion planner for reliable behavior synthesis by automatic detection of infeasible plans.
\newblock In \emph{Advances in Neural Information Processing Systems (NeurIPS)}, 2023{\natexlab{b}}.

\bibitem[Lee et~al.(2026)Lee, Luo, Tong, and Choi]{lee2026refining}
Kyowoon Lee, Yunhao Luo, Anh Tong, and Jaesik Choi.
\newblock Refining compositional diffusion for reliable long-horizon planning.
\newblock In \emph{Advances in Neural Information Processing Systems (NeurIPS)}, 2026.

\bibitem[Lee et~al.(2023{\natexlab{c}})Lee, Kim, Kim, and Sung]{lee2023syncdiffusion}
Yuseung Lee, Kunho Kim, Hyunjin Kim, and Minhyuk Sung.
\newblock Syncdiffusion: Coherent montage via synchronized joint diffusions.
\newblock In \emph{Advances in Neural Information Processing Systems (NeurIPS)}, 2023{\natexlab{c}}.

\bibitem[Liang et~al.(2023)Liang, Mu, Ding, Ni, Tomizuka, and Luo]{liang2023adaptdiffuser}
Zhixuan Liang, Yao Mu, Mingyu Ding, Fei Ni, Masayoshi Tomizuka, and Ping Luo.
\newblock Adaptdiffuser: Diffusion models as adaptive self-evolving planners.
\newblock In \emph{International Conference on Machine Learning (ICML)}, 2023.

\bibitem[Lipman et~al.(2022)Lipman, Chen, Ben-Hamu, Nickel, and Le]{lipman2022flow}
Yaron Lipman, Ricky~TQ Chen, Heli Ben-Hamu, Maximilian Nickel, and Matt Le.
\newblock Flow matching for generative modeling.
\newblock \emph{arXiv preprint arXiv:2210.02747}, 2022.

\bibitem[Lugmayr et~al.(2022)Lugmayr, Danelljan, Romero, Yu, Timofte, and Van~Gool]{lugmayr2022repaint}
Andreas Lugmayr, Martin Danelljan, Andres Romero, Fisher Yu, Radu Timofte, and Luc Van~Gool.
\newblock Repaint: Inpainting using denoising diffusion probabilistic models.
\newblock In \emph{IEEE/CVF Conference on Computer Vision and Pattern Recognition (CVPR)}, 2022.

\bibitem[Luo et~al.(2025)Luo, Mishra, Du, and Xu]{luo2025generative}
Yunhao Luo, Utkarsh~A Mishra, Yilun Du, and Danfei Xu.
\newblock Generative trajectory stitching through diffusion composition.
\newblock In \emph{Advances in Neural Information Processing Systems (NeurIPS)}, 2025.

\bibitem[Lynch et~al.(2020)Lynch, Khansari, Xiao, Kumar, Tompson, Levine, and Sermanet]{lynch2020learning}
Corey Lynch, Mohi Khansari, Ted Xiao, Vikash Kumar, Jonathan Tompson, Sergey Levine, and Pierre Sermanet.
\newblock Learning latent plans from play.
\newblock In \emph{Conference on robot learning}, 2020.

\bibitem[Meng et~al.(2022)Meng, He, Song, Song, Wu, Zhu, and Ermon]{meng2022sdedit}
Chenlin Meng, Yutong He, Yang Song, Jiaming Song, Jiajun Wu, Jun-Yan Zhu, and Stefano Ermon.
\newblock Sdedit: Guided image synthesis and editing with stochastic differential equations.
\newblock In \emph{International Conference on Learning Representations (ICLR)}, 2022.

\bibitem[Mishra et~al.(2023)Mishra, Xue, Chen, and Xu]{mishra2023generative}
Utkarsh~Aashu Mishra, Shangjie Xue, Yongxin Chen, and Danfei Xu.
\newblock Generative skill chaining: Long-horizon skill planning with diffusion models.
\newblock In \emph{Conference on Robot Learning}, pp.\  2905--2925. PMLR, 2023.

\bibitem[Mishra et~al.(2026)Mishra, He, Chen, and Xu]{mishra2026compositional}
Utkarsh~Aashu Mishra, David He, Yongxin Chen, and Danfei Xu.
\newblock Compositional diffusion with guided search for long-horizon planning.
\newblock In \emph{International Conference on Learning Representations (ICLR)}, 2026.

\bibitem[Park et~al.(2023)Park, Ghosh, Eysenbach, and Levine]{park2023hiql}
Seohong Park, Dibya Ghosh, Benjamin Eysenbach, and Sergey Levine.
\newblock Hiql: Offline goal-conditioned rl with latent states as actions.
\newblock In \emph{Advances in Neural Information Processing Systems (NeurIPS)}, 2023.

\bibitem[Park et~al.(2024)Park, Rybkin, and Levine]{park2024metra}
Seohong Park, Oleh Rybkin, and Sergey Levine.
\newblock Metra: Scalable unsupervised rl with metric-aware abstraction.
\newblock In \emph{International Conference on Learning Representations (ICLR)}, 2024.

\bibitem[Park et~al.(2025)Park, Frans, Eysenbach, and Levine]{park2025ogbench}
Seohong Park, Kevin Frans, Benjamin Eysenbach, and Sergey Levine.
\newblock Ogbench: Benchmarking offline goal-conditioned rl.
\newblock In \emph{International Conference on Learning Representations (ICLR)}, 2025.

\bibitem[Radford et~al.(2021)Radford, Kim, Hallacy, Ramesh, Goh, Agarwal, Sastry, Askell, Mishkin, Clark, et~al.]{radford2021learning}
Alec Radford, Jong~Wook Kim, Chris Hallacy, Aditya Ramesh, Gabriel Goh, Sandhini Agarwal, Girish Sastry, Amanda Askell, Pamela Mishkin, Jack Clark, et~al.
\newblock Learning transferable visual models from natural language supervision.
\newblock In \emph{International Conference on Machine Learning (ICML)}, 2021.

\bibitem[Robbins(1992)]{robbins1992empirical}
Herbert~E Robbins.
\newblock An empirical bayes approach to statistics.
\newblock In \emph{Breakthroughs in Statistics: Foundations and basic theory}, pp.\  388--394. Springer, 1992.

\bibitem[Rombach et~al.(2022)Rombach, Blattmann, Lorenz, Esser, and Ommer]{rombach2022high}
Robin Rombach, Andreas Blattmann, Dominik Lorenz, Patrick Esser, and Bj{\"o}rn Ommer.
\newblock High-resolution image synthesis with latent diffusion models.
\newblock In \emph{IEEE/CVF Conference on Computer Vision and Pattern Recognition (CVPR)}, 2022.

\bibitem[{\v{S}}id{\'a}k(1967)]{sidak1967rectangular}
Zbyn{\v{e}}k {\v{S}}id{\'a}k.
\newblock Rectangular confidence regions for the means of multivariate normal distributions.
\newblock \emph{Journal of the American statistical association}, 62\penalty0 (318):\penalty0 626--633, 1967.

\bibitem[Song et~al.(2021)Song, Meng, and Ermon]{song2021denoising}
Jiaming Song, Chenlin Meng, and Stefano Ermon.
\newblock Denoising diffusion implicit models.
\newblock In \emph{International Conference on Learning Representations (ICLR)}, 2021.

\bibitem[Sun et~al.(2026)Sun, Mishra, Lu, Xu, and Armeni]{sun2026energy}
Tao Sun, Utkarsh~Aashu Mishra, Jiaxin Lu, Danfei Xu, and Iro Armeni.
\newblock Energy-based compositional diffusion planning.
\newblock In \emph{International Conference on Machine Learning (ICML)}, 2026.

\bibitem[Tumanyan et~al.(2023)Tumanyan, Geyer, Bagon, and Dekel]{tumanyan2023plug}
Narek Tumanyan, Michal Geyer, Shai Bagon, and Tali Dekel.
\newblock Plug-and-play diffusion features for text-driven image-to-image translation.
\newblock In \emph{2023 IEEE/CVF Conference on Computer Vision and Pattern Recognition (CVPR)}, pp.\  1921--1930. IEEE, 2023.

\bibitem[Wang et~al.(2023)Wang, Torralba, Isola, and Zhang]{wang2023optimal}
Tongzhou Wang, Antonio Torralba, Phillip Isola, and Amy Zhang.
\newblock Optimal goal-reaching reinforcement learning via quasimetric learning.
\newblock In \emph{International Conference on Machine Learning (ICML)}, 2023.

\bibitem[Wang et~al.(2022)Wang, Hunt, and Zhou]{wang2023diffusion}
Zhendong Wang, Jonathan~J Hunt, and Mingyuan Zhou.
\newblock Diffusion policies as an expressive policy class for offline reinforcement learning.
\newblock \emph{arXiv preprint arXiv:2208.06193}, 2022.

\bibitem[Xu et~al.(2023)Xu, Deng, Cheng, Tian, Liu, and Jaakkola]{xu2023restart}
Yilun Xu, Mingyang Deng, Xiang Cheng, Yonglong Tian, Ziming Liu, and Tommi Jaakkola.
\newblock Restart sampling for improving generative processes.
\newblock In \emph{Advances in Neural Information Processing Systems (NeurIPS)}, 2023.

\bibitem[Yeo et~al.(2025)Yeo, Kim, and Sung]{yeo2025stochsync}
Kyeongmin Yeo, Jaihoon Kim, and Minhyuk Sung.
\newblock Stochsync: Stochastic diffusion synchronization for image generation in arbitrary spaces.
\newblock In \emph{International Conference on Learning Representations (ICLR)}, 2025.

\bibitem[Yoon et~al.(2025)Yoon, Cho, Baek, Bengio, and Ahn]{yoon2025monte}
Jaesik Yoon, Hyeonseo Cho, Doojin Baek, Yoshua Bengio, and Sungjin Ahn.
\newblock Monte carlo tree diffusion for system 2 planning.
\newblock In \emph{International Conference on Machine Learning (ICML)}, 2025.

\bibitem[Zhang et~al.(2023)Zhang, Song, Huang, Chen, and Liu]{zhang2023diffcollage}
Qinsheng Zhang, Jiaming Song, Xun Huang, Yongxin Chen, and Ming-Yu Liu.
\newblock Diffcollage: Parallel generation of large content with diffusion models.
\newblock In \emph{2023 IEEE/CVF Conference on Computer Vision and Pattern Recognition (CVPR)}, pp.\  10188--10198. IEEE, 2023.

\bibitem[Zhang et~al.(2018)Zhang, Isola, Efros, Shechtman, and Wang]{zhang2018unreasonable}
Richard Zhang, Phillip Isola, Alexei~A Efros, Eli Shechtman, and Oliver Wang.
\newblock The unreasonable effectiveness of deep features as a perceptual metric.
\newblock In \emph{IEEE/CVF Conference on Computer Vision and Pattern Recognition (CVPR)}, 2018.

\end{thebibliography}
\bibliographystyle{iclr2027_conference}

\newpage
\clearpage
\appendix

\startcontents[appendix]

\begin{center}
{\Large\bfseries Appendix:}

\vspace{0.5em}

{\large\bfseries Compositional Diffusion with Maximal-Noise Transitions \\ for Long-Horizon Planning}
\end{center}

\vspace{0.8em}

\section*{Contents}

\printcontents[appendix]{ap}{1}{%
    \setcounter{tocdepth}{2}%
}

\vspace{1em}

\newpage
\section{Algorithm}
\label{app:algorithm}

\cref{alg:maxcd} summarizes the MaxCD transition.
At each step, the noise prediction is computed once for each local plan and reused in both transition candidates, together with the denoised estimate.
The candidates use independent Gaussian draws.
Orthogonality allows the spectral candidate to use one Gaussian draw for both bands.
Setting $\rho=1$ recovers the full-band maximal-noise transition in \cref{eq:maximal} on the selected overlaps.

\def\NoNumber#1{\STATE #1}
\begin{algorithm}[H]
    \caption{\textbf{Maximal-Noise Compositional Diffusion}}
    \label{alg:maxcd}
    \begin{algorithmic}[1]
        \STATE \textbf{Input:} denoiser $\bs{\epsilon}_\theta$, number of local plans $M$, noise-level threshold $\gamma$, spectral bandwidth $\rho$
        \STATE \textbf{Output:} global plan $\bs{\tau}$
        \NoNumber{\small\texttt{// overlap masks of the interior local plans}}
        \STATE $\mathbf{m}_j \gets$ one on the overlaps and zero elsewhere for $1<j<M$, with $\mathbf{m}_1=\mathbf{m}_M=\mathbf{0}$
        \NoNumber{\small\texttt{// initialize the local plans}}
        \STATE $y_j^{(T)}\sim\mathcal{N}(\mathbf{0},\mathbf{I})$ for $j=1,\ldots,M$
        \FOR{$t=T,\ldots,1$}
            \FOR{$j=1,\ldots,M$ \textbf{in parallel}}
                \NoNumber{\small\texttt{// independent Gaussian noise for the two candidates}}
                \STATE $\mathbf{z},\mathbf{z}'\stackrel{\mathrm{iid}}{\sim}\mathcal{N}(\mathbf{0},\mathbf{I})$
                \NoNumber{\small\texttt{// denoised estimate with neighbor conditioning (Eq.~(\ref*{eq:tweedie}))}}
                \STATE $\hat{y}_{j,0}^{(t)}\gets\frac{1}{\sqrt{\alpha_t}}\bigl(y_j^{(t)}-\sqrt{1-\alpha_t}\,\bs{\epsilon}_\theta(y_j^{(t)},t)\bigr)$
                \NoNumber{\small\texttt{// original transition of the sampler (Eq.~(\ref*{eq:ddim}))}}
                \STATE $\tilde{y}_j^{(t-1)}\gets\sqrt{\alpha_{t-1}}\,\hat{y}_{j,0}^{(t)}+\sqrt{1-\alpha_{t-1}-\sigma_t^2}\,\bs{\epsilon}_\theta(y_j^{(t)},t)+\sigma_t\,\mathbf{z}'$
                \IF{$t/T>\gamma$}
                    \NoNumber{\small\texttt{// spectral split: original high-frequency update (Eq.~(\ref*{eq:spectral}))}}
                    \STATE $\begin{aligned}[t]
                        \bar y_{j,\rho}^{(t-1)}\gets\sqrt{\alpha_{t-1}}\,\hat y_{j,0}^{(t)}
                        &+\sqrt{1-\alpha_{t-1}}\,\mathcal{L}_\rho\mathbf{z}\\
                        &+\mathcal{H}_\rho\!\Bigl(
                        \sqrt{1-\alpha_{t-1}-\sigma_t^2}\,{\epsilon}_\theta(y_j^{(t)},t)
                        +\sigma_t\mathbf{z}\Bigr)
                    \end{aligned}$
                    \NoNumber{\small\texttt{// apply the transition to overlaps (Eq.~(\ref*{eq:masked}))}}
                    \STATE $y_j^{(t-1)}\gets\mathbf{m}_j\odot\bar{y}_{j,\rho}^{(t-1)}+(1-\mathbf{m}_j)\odot\tilde{y}_j^{(t-1)}$
                \ELSE
                    \STATE $y_j^{(t-1)}\gets\tilde{y}_j^{(t-1)}$
                \ENDIF
            \ENDFOR
        \ENDFOR
        \STATE $\bs{\tau}\gets$ blend the final local plans $y_1^{(0)},\ldots,y_M^{(0)}$ over their overlaps
        \STATE \textbf{return} $\bs{\tau}$
    \end{algorithmic}
\end{algorithm}

\section{Limitations and Future work}\label{app:limitation}
\ours{} operates on pretrained local diffusion models, so the quality of the composed plans depends on the local behaviors learned from the training data.
The maximal-noise transition also changes the sampling distribution of a single local plan, even with an exact denoiser, by contracting samples toward modes of the local model and reducing the spread within a mode (\cref{app:shift_toy}). This contraction is the intended effect on overlaps, where a mode-averaged state lies between modes, but it can remove rare modes and fine details elsewhere, which is why we restrict the transition to overlaps, low frequencies, and $t/T>\gamma$ (\cref{tab:ablation_gamma,tab:ablation_rho,tab:dev_overlap}).
As in existing compositional planners \citep{luo2025generative,mishra2026compositional}, we specify the number of local plans before sampling, which determines the total planning horizon.
Future work could estimate the temporal distance between the start and goal using representations learned by methods such as METRA \citep{park2024metra}, and use this estimate to adaptively choose the number of local plans. Extending our sampling strategy to compositional planning with flow-matching models \citep{lipman2022flow} is another interesting direction for future work.
\clearpage
\section{Proofs}
\label{app:proofs}

\subsection{Proof of \texorpdfstring{\cref{prop:repeated}}{Proposition \getrefnumber{prop:repeated}}}
\label{app:proof_repeated}

\begingroup\color{black}
\begingroup
\colorlet{blue}{black}
\Repeatedprop*
\endgroup

\begin{proof}
Index the states in denoising order by $t_k=t_{\mathrm{hi}}-k$ for $k=0,\ldots,K$, so that $t_0=t_{\mathrm{hi}}$ and $t_K=t_{\mathrm{lo}}$.
Within this proof, write $s_k=\sqrt{1-\alpha_{t_k}}$ for the noise standard deviation at state $k$, and use $\sigma_k$ and $Z_k$ for the variables $\sigma_{t_k}$ and $z_{t_k}$ of transition $k=0,\ldots,K-1$.

\textbf{A Gaussian reference process.}
By \cref{eq:tweedie,eq:mode-avg}, the corresponding scalar noise prediction inside the region is $y^{(t_k)}/s_k$.
The denoised-estimate term is zero there, so \cref{eq:ddim} reduces to the linear update in \cref{eq:mode-trans}.
To study the first exit, define a reference process $Y_k$ by extending this update to all coordinate values:
\begin{align}
    \label{eq:y_reference}
    Y_0=y^{(t_0)},
    \qquad
    Y_{k+1}
    =\frac{\sqrt{s_{k+1}^2-\sigma_k^2}}{s_k}\,Y_k+\sigma_k Z_k.
\end{align}
This process uses the original coordinates and the same Gaussian noise samples as $y^{(t_k)}$.
If the initial state is inside the region, the two processes follow the same update until and including the first exit.
They therefore leave the region at the same step, although their later states can differ.
Consequently,
\begin{align}
    \label{eq:first_exit_equivalence}
    \bigl\{|y^{(t_k)}|\le b s_k\text{ for all }0\le k\le K\bigr\}
    =\bigl\{|Y_k|\le b s_k\text{ for all }0\le k\le K\bigr\}.
\end{align}
It suffices to compute the probability for $Y_k$.
Write $A_k=\{|Y_k|\le b s_k\}$ and $q_b=2\Phi(b)-1$.

\textbf{Gaussian marginals and the probability bound.}
We first use the unconditioned initial distribution $Y_0\sim\mathcal{N}(0,s_0^2)$ and condition on $A_0$ after obtaining the joint probability bound.
The recursion in \cref{eq:y_reference} is linear with deterministic coefficients, so $(Y_0,\ldots,Y_K)$ is a centered Gaussian vector.
Since $Y_k$ depends only on $Y_0,Z_0,\ldots,Z_{k-1}$, it is independent of $Z_k$.
Starting from $\operatorname{Var}(Y_0)=s_0^2$, induction gives
\begin{align*}
    \operatorname{Var}(Y_{k+1})
    &=\frac{s_{k+1}^2-\sigma_k^2}{s_k^2}\operatorname{Var}(Y_k)+\sigma_k^2\\
    &=s_{k+1}^2-\sigma_k^2+\sigma_k^2
    =s_{k+1}^2.
\end{align*}
Thus $Y_k\sim\mathcal{N}(0,s_k^2)$ and
\[
    \Pr(A_k)
    =\Pr(-b s_k\le Y_k\le b s_k)
    =\Phi(b)-\Phi(-b)
    =q_b
\]
for every $k$.
Applying the rectangle inequality of \citet[Corollary~1]{sidak1967rectangular} gives
\[
    \Pr\!\left(\bigcap_{k=0}^{K}A_k\right)
    \ge \prod_{k=0}^{K}\Pr(A_k)
    =q_b^{K+1}.
\]
The inequality also applies to singular Gaussian vectors.
Since $q_b>0$, conditioning on $A_0$ yields
\[
    \Pr\!\left(\bigcap_{k=1}^{K}A_k\,\middle|\,A_0\right)
    =\frac{\Pr(\bigcap_{k=0}^{K}A_k)}{q_b}
    \ge q_b^K.
\]
Together with \cref{eq:first_exit_equivalence}, this proves \cref{eq:survival} for the original coordinate.

\textbf{Equality condition.}
If $\sigma_k=s_{k+1}$ for every $k$, then $Y_{k+1}=s_{k+1}Z_k$ and all reference states are independent.
The conditional probability is therefore $q_b^K$.
For the converse, the covariance of two successive states is
\[
    \operatorname{Cov}(Y_k,Y_{k+1})
    =\frac{\sqrt{s_{k+1}^2-\sigma_k^2}}{s_k}\operatorname{Var}(Y_k)
    =s_k\sqrt{s_{k+1}^2-\sigma_k^2}.
\]
Their correlation is therefore
\begin{align}
    \label{eq:reference_correlation}
    \rho_k
    =\frac{\operatorname{Cov}(Y_k,Y_{k+1})}{s_k s_{k+1}}
    =\sqrt{1-\frac{\sigma_k^2}{s_{k+1}^2}}.
\end{align}
It is positive whenever $\sigma_k<s_{k+1}$.
Let $F(\rho)$ be the probability that a standard bivariate normal pair with correlation $\rho$ lies in $[-b,b]^2$.
For $0\le\rho<1$, denote its density by $\phi_2(x,y;\rho)$.
Direct differentiation gives
$\partial_\rho\phi_2=\partial_x\partial_y\phi_2$.
Integrating over $[-b,b]^2$ yields
\begin{align*}
    F'(\rho)
    &=\phi_2(b,b;\rho)-\phi_2(b,-b;\rho)
      -\phi_2(-b,b;\rho)+\phi_2(-b,-b;\rho)\\
    &=2\phi_2(b,b;\rho)
      \left(1-\exp\!\left[-\frac{2\rho b^2}{1-\rho^2}\right]\right).
\end{align*}
Here we used
$\phi_2(b,-b;\rho)=\phi_2(b,b;\rho)\exp[-2\rho b^2/(1-\rho^2)]$.
Thus $F(0)=q_b^2$ and $F'(\rho)>0$ for $0<\rho<1$.
At $\rho=1$, the two coordinates are equal almost surely, so $F(1)=q_b>q_b^2$.
It follows that $F(\rho)>q_b^2$ whenever $\rho>0$.

Now suppose $\sigma_k<s_{k+1}$ for some $k$, so that $\rho_k>0$.
The pair $(Y_k/s_k,Y_{k+1}/s_{k+1})$ has standard normal marginals and correlation $\rho_k$, so
$\Pr(A_k\cap A_{k+1})=F(\rho_k)$.
Applying \citet[Theorem~1]{sidak1967rectangular} repeatedly to the coordinates outside this pair gives
\[
    \Pr\!\left(\bigcap_{i=0}^{K}A_i\right)
    \ge q_b^{K-1}F(\rho_k)
    >q_b^{K+1}.
\]
Dividing by $q_b$ shows that \cref{eq:survival} is strict.
Therefore equality holds if and only if $\sigma_k=s_{k+1}$ for every $k$.

Finally, if $\sigma_k=0$ for every $k$, then \cref{eq:y_reference} gives
\[
    Y_{k+1}=\frac{s_{k+1}}{s_k}Y_k,
    \qquad
    Y_k=\frac{s_k}{s_0}Y_0.
\]
Hence $|Y_k|\le b s_k$ is equivalent to $|Y_0|\le b s_0$ for every $k$.
Conditioned on $A_0$, the process remains inside with probability one.
\end{proof}

\paragraph{Equivalent normalized formulation.}
Define $R_k=Y_k/s_k$, which measures the same coordinate in units of the current noise standard deviation.
Dividing \cref{eq:y_reference} by the \emph{next} noise standard deviation $s_{k+1}$ gives
\begin{align*}
    R_{k+1}
    =\frac{Y_{k+1}}{s_{k+1}}
    &=\frac{\sqrt{s_{k+1}^2-\sigma_k^2}}{s_k s_{k+1}}Y_k
      +\frac{\sigma_k}{s_{k+1}}Z_k\\
    &=\sqrt{1-\frac{\sigma_k^2}{s_{k+1}^2}}\,R_k
      +\frac{\sigma_k}{s_{k+1}}Z_k.
\end{align*}
With $\rho_k$ defined in \cref{eq:reference_correlation}, we have
$\sigma_k/s_{k+1}=\sqrt{1-\rho_k^2}$.
The update can therefore be written as
\begin{align}
    \label{eq:ar}
    R_{k+1}
    =\rho_k R_k+\sqrt{1-\rho_k^2}\,Z_k,
    \qquad
    \rho_k=\sqrt{1-\frac{\sigma_k^2}{1-\alpha_{t_{k+1}}}}.
\end{align}
Before the first exit, $R_k=y^{(t_k)}/s_k$.
The condition $|Y_k|\le b s_k$ is equivalent to $|R_k|\le b$, so normalization leaves the first-exit event unchanged.
It makes the region $[-b,b]$ and the marginal distribution $\mathcal{N}(0,1)$ the same at every step.
These marginals refer to the unconditioned reference process, whereas \cref{prop:repeated} conditions on starting inside the region.

\Needspace{11\baselineskip}
\paragraph{Nonzero averaged estimates.}
The choice of zero for the averaged estimate can be replaced by any fixed value $m$.
Suppose $\hat{y}_0^{(t_k)}=m$ whenever $|y^{(t_k)}-\sqrt{\alpha_{t_k}}\,m|\le b s_k$.
Inside this shifted region, the same substitution gives
\[
    y^{(t_{k+1})}-\sqrt{\alpha_{t_{k+1}}}\,m
    =\frac{\sqrt{s_{k+1}^2-\sigma_k^2}}{s_k}
      \bigl(y^{(t_k)}-\sqrt{\alpha_{t_k}}\,m\bigr)+\sigma_k Z_k.
\]
The proof then applies to regions
$|y^{(t_k)}-\sqrt{\alpha_{t_k}}\,m|\le b s_k$, with initial law
$y^{(t_0)}\sim\mathcal{N}(\sqrt{\alpha_{t_0}}\,m,s_0^2)$.
Thus setting the midpoint to zero is a choice of coordinates.
The assumption in \cref{eq:mode-avg} is that the estimate remains at this fixed midpoint throughout the region.
\endgroup

\subsection{Effect of the Denoising Schedule}
\label{app:proof_grid}

We examine the dependence between the initial and final states of the reference process when the number of denoising steps increases.
Consider DDPM sampling with the posterior variance, corresponding to $\eta=1$ in the parameterization of \citet{song2021denoising}.
This is the stochastic transition used for CompDiffuser in \cref{fig:toy}.
Here, let $t_0>\cdots>t_K$ be any denoising grid with $0<\alpha_{t_0}<\cdots<\alpha_{t_K}<1$.
The grid contains $K$ transitions, and adjacent selected times need not differ by one.
Write $\sigma_k$ for the standard deviation of the transition from $t_k$ to $t_{k+1}$, with $R_0\sim\mathcal N(0,1)$ independent of the mutually independent $Z_k\sim\mathcal N(0,1)$.
Let $\ell_k=\log\bigl(\alpha_{t_k}/(1-\alpha_{t_k})\bigr)$ denote the log signal-to-noise ratio.
For the reference process in \cref{eq:ar},
\begin{align}
    \label{eq:grid}
    \operatorname{Corr}(R_0,R_K)
    =\prod_{k=0}^{K-1}\rho_k
    =e^{-(\ell_K-\ell_0)/2}.
\end{align}

The variance for a transition from $t_k$ to $t_{k+1}$ is
\[
    \sigma_k^2
    =\frac{1-\alpha_{t_{k+1}}}{1-\alpha_{t_k}}
      \left(1-\frac{\alpha_{t_k}}{\alpha_{t_{k+1}}}\right).
\]
Substituting into \cref{eq:ar} gives
\begin{align*}
    \rho_k^2
    &=1-\frac{\sigma_k^2}{1-\alpha_{t_{k+1}}}\\
    &=\frac{\alpha_{t_k}(1-\alpha_{t_{k+1}})}
            {\alpha_{t_{k+1}}(1-\alpha_{t_k})}\\
    &=e^{-(\ell_{k+1}-\ell_k)}.
\end{align*}
Since $\rho_k\ge0$, we have $\rho_k=e^{-(\ell_{k+1}-\ell_k)/2}$.

For $i\le j$, the independence of $Z_j$ from the previous states gives
\[
    \operatorname{Cov}(R_i,R_{j+1})
    =\rho_j\operatorname{Cov}(R_i,R_j).
\]
Iterating this identity and using the unit marginal variances yields, for $i<j$,
\[
    \operatorname{Corr}(R_i,R_j)
    =\prod_{m=i}^{j-1}\rho_m
    =e^{-(\ell_j-\ell_i)/2}.
\]
Taking $i=0$ and $j=K$ proves \cref{eq:grid}.
The endpoint correlation depends only on the initial and final noise levels, so refining the grid between them leaves it unchanged.
This provides a possible explanation for the limited improvement in \cref{fig:toy_d}, although the probability of escape can still change with the intermediate noise levels.

\clearpage
\begingroup\color{black}
\section{Extended Related Work}
\label{app:ext_related}

\paragraph{Trajectory Stitching and Horizon Extension.}
Trajectory stitching can extend the training data as well as the plans generated at inference time.
SCoTS \citep{lee2025scots} constructs a dataset of longer trajectories from short segments for training a long-horizon planner.
Extendable Planning via Multiscale Diffusion \citep{chen2025extendable} combines progressive trajectory extension with hierarchical planning across temporal scales.
These approaches address the limited horizon of the training trajectories.
\ours{} operates with pretrained local planners at inference time and requires no additional training data or retraining.

\paragraph{Plan Refinement and Composition.}
Plan-refinement methods use different signals to identify and correct infeasible trajectories.
RGG \citep{lee2023refining} learns to predict the restoration gap and uses its guidance to refine sampled plans, with an attribution-map regularizer to stabilize the guidance.
LoMAP \citep{lee2025local} uses local approximations of the data manifold to project intermediate samples.
ECD \citep{sun2026energy} derives a global energy from local bridge potentials and uses its negative gradient, including the dependence of the interior of each plan on its boundaries.
\ours{} examines how the transition between noise levels affects mode-averaging while retaining the denoised estimates and composition rule of the base sampler.

\paragraph{Compositional Image Generation.}
Pretrained image models can generate outputs beyond their training resolution by composing overlapping windows.
MultiDiffusion \citep{bartal2023multidiffusion} fuses local diffusion updates through an optimization over the shared image.
DiffCollage \citep{zhang2023diffcollage} represents large outputs with a factor graph and composes local scores.
SyncDiffusion \citep{lee2023syncdiffusion} uses gradients of a perceptual loss between denoised windows to improve global consistency.
SyncTweedies \citep{kim2024synctweedies} synchronizes the outputs of Tweedie's formula in a canonical space shared by multiple diffusion processes.
\ours{} retains the denoised estimates and composition rule of the base sampler, and applies the spectral split to spatial frequencies when generating panoramas.

\paragraph{Stochastic Sampling and Re-noising.}
\citet{karras2022elucidating} explain how the Langevin component of stochastic sampling can correct errors accumulated in earlier steps.
SDEdit \citep{meng2022sdedit} adds noise to an input image and denoises it with a pretrained model to balance fidelity to the input and realism.
RePaint \citep{lugmayr2022repaint} repeatedly re-noises and denoises samples while conditioning on the known image regions.
Restart sampling \citep{xu2023restart} alternates additional forward noising steps with backward ODE sampling to reduce accumulated errors.
Our analysis focuses on the persistence of mode-averaging in compositional planning.
\endgroup

\begingroup\color{black}
\clearpage
\section{Implementation Details}
\label{app:impl_detail}

\begingroup\color{black}
\subsection{Environments and Datasets}
\label{app:envs}
We use the \texttt{stitch} and \texttt{play} datasets from OGBench \citep{park2025ogbench}, a benchmark for offline goal-conditioned reinforcement learning.
The environments and evaluation settings are summarized in \cref{tab:env_datasets}.

\textbf{Locomotion.} We evaluate maze navigation in \texttt{pointmaze}, \texttt{antmaze}, and \texttt{humanoidmaze} across \texttt{Medium}, \texttt{Large}, and \texttt{Giant} layouts.
The agent must reach a specified goal position, while the \texttt{stitch} datasets provide short navigation segments that must be combined to cover longer distances.

\textbf{Object Manipulation.} In \texttt{cube}, a robot arm arranges one to four cubes into target configurations through pick-and-place actions.
The \texttt{play} datasets contain unstructured object interactions.
We also evaluate \texttt{antsoccer}, where an ant must approach a ball and dribble it to a goal.
Its \texttt{stitch} datasets contain separate navigation and dribbling trajectories, requiring these behaviors to be combined during evaluation.

\begin{table}[ht]
	\centering
	\color{black}
	\caption{\textbf{OGBench environments and evaluation settings.} Episode limits are measured in environment steps, and $M$ is the initial number of composed local plans.}
	\label{tab:env_datasets}
	\vspace{1mm}
	\setlength{\tabcolsep}{6pt}
	\resizebox{\textwidth}{!}{%
	\begin{tabular}{llllcc}
		\toprule
		\textbf{Environment} & \textbf{Type} & \textbf{Size} & \textbf{Dataset Name} & \textbf{Max. Steps} & $M$ \\
		\midrule
		\multirow[c]{3}{*}{\texttt{pointmaze}} & \multirow[c]{3}{*}{\texttt{stitch}}
		 & \texttt{Medium} & pointmaze-medium-stitch-v0 & 1000 & 3 \\
		 & & \texttt{Large} & pointmaze-large-stitch-v0 & 1000 & 6 \\
		 & & \texttt{Giant} & pointmaze-giant-stitch-v0 & 1000 & 8 \\
		\midrule
		\multirow[c]{3}{*}{\texttt{antmaze}} & \multirow[c]{3}{*}{\texttt{stitch}}
		 & \texttt{Medium} & antmaze-medium-stitch-v0 & 1000 & 3 \\
		 & & \texttt{Large} & antmaze-large-stitch-v0 & 1000 & 6 \\
		 & & \texttt{Giant} & antmaze-giant-stitch-v0 & 2000 & 9 \\
		\midrule
		\multirow[c]{3}{*}{\makecell[l]{\texttt{humanoid}\\\texttt{maze}}} & \multirow[c]{3}{*}{\texttt{stitch}}
		 & \texttt{Medium} & humanoidmaze-medium-stitch-v0 & 5000 & 4 \\
		 & & \texttt{Large} & humanoidmaze-large-stitch-v0 & 5000 & 6 \\
		 & & \texttt{Giant} & humanoidmaze-giant-stitch-v0 & 8000 & 11 \\
		\midrule
		\multirow[c]{2}{*}{\texttt{antsoccer}} & \multirow[c]{2}{*}{\texttt{stitch}}
		 & \texttt{Arena} & antsoccer-arena-stitch-v0 & 5000 & 5 \\
		 & & \texttt{Medium} & antsoccer-medium-stitch-v0 & 5000 & 6 \\
		\midrule
		\multirow[c]{4}{*}{\texttt{cube}} & \multirow[c]{4}{*}{\texttt{play}}
		 & \texttt{Single} & cube-single-play-v0 & 2000 & 2 \\
		 & & \texttt{Double} & cube-double-play-v0 & 2000 & 5 \\
		 & & \texttt{Triple} & cube-triple-play-v0 & 2000 & 10 \\
		 & & \texttt{Quadruple} & cube-quadruple-play-v0 & 2000 & 10 \\
		\bottomrule
	\end{tabular}}
\end{table}

\subsection{Pretrained Planners and Low-Level Controllers}
\label{app:arch}
We build on the public CompDiffuser implementation\footnote{\url{https://github.com/devinluo27/comp_diffuser_release}} \citep{luo2025generative}.
For each environment, the compositional planners use the same pretrained local model, whose parameters remain fixed during evaluation.
The 2D \texttt{pointmaze}, \texttt{antmaze}, and \texttt{humanoidmaze} planners use conditional temporal U-Nets.
The 15D and 29D \texttt{antmaze} planners and the 17D \texttt{antsoccer} planner use DiT-based denoisers.
The models encode the noisy overlaps of neighboring local plans as conditioning inputs and directly predict the clean local plan.
For the sampling transitions, we recover the corresponding noise prediction from the clean estimate using \cref{eq:tweedie}.

\texttt{PointMaze}, \texttt{AntMaze}, and \texttt{HumanoidMaze} planning in \cref{tab:locomotion} uses the 2D $x$-$y$ position.
The spectral split ablation in \cref{tab:ablation_spectral} additionally uses the 15D \texttt{antmaze} state, which includes joint positions, and the full 29D state, which also includes velocities.
The 17D \texttt{antsoccer} state contains the $x$-$y$ positions of the ant and ball and the joint positions of the ant.
Local plan lengths and overlap lengths are listed in \cref{tab:impl_hyperparams}.
For \texttt{cube}, we use a DiT-based planner on the full state, including robot arm joint positions and cube poses.

The generated state trajectories are executed by low-level controllers \citep{park2023hiql,lee2023adaptive}.
Following \citet{luo2025generative}, we use a proportional-derivative (PD) controller for \texttt{pointmaze} and learned inverse dynamics models for \texttt{antmaze}, \texttt{humanoidmaze}, and \texttt{antsoccer}.
These inverse dynamics models map the current observation and a planned subgoal to an action.
For \texttt{cube}, we use Diffusion Q-Learning (DQL) policies \citep{wang2023diffusion} conditioned on the current state and a planned subgoal.

\subsection{Evaluation Protocol}
\label{app:eval_protocol}
We evaluate on the $5$ tasks provided for each OGBench environment \citep{park2025ogbench}.
For each random seed, we run $20$ episodes per task and average the success rate over all $100$ episodes.
Success is determined by the goal-reaching criterion of the environment.
We report the mean and standard deviation of these success rates across $5$ random seeds.
The base compositional sampler uses $50$ DDIM steps with classifier-free guidance weight $2$.
Initial candidate budgets are listed in \cref{tab:impl_hyperparams}.
We select the candidate with the smallest average discrepancy between overlapping local plans and merge its overlaps by exponential blending, following \citet{luo2025generative}.
Method-specific sampling settings are described in \cref{app:baselines}.
During execution, we use the adaptive replanning procedure of CompDiffuser.
A new plan is generated from the current state when the distance to the current subgoal exceeds a prescribed threshold or the current plan is exhausted.
The number of local plans is reduced according to the executed portion of the trajectory as replanning proceeds.
The episode ends when the goal is reached or the environment-step limit in \cref{tab:env_datasets} is reached.

\subsection{Hyperparameters of \ours}
\label{app:hparams}
The two hyperparameters of \ours{} are the noise-level threshold $\gamma$ and the spectral bandwidth $\rho$.
We use a single default configuration, $\gamma=0.2$ and $\rho=0.25$, for OGBench and panorama generation.
\cref{tab:impl_hyperparams} summarizes these values together with the sampler settings for each environment.
In the ablations of \cref{app:add_ablation}, we vary one parameter at a time while keeping the other at its default.

For planning, we apply the spectral transition on the overlaps of local plans with two neighbors when $t/T>\gamma$, and retain the original transition on the remaining coordinates and at lower noise levels.
The projection $\mathcal{L}_\rho$ is implemented by a discrete Fourier transform along the temporal axis, independently for each state coordinate, with frequencies normalized by the Nyquist frequency.
For panoramas, we average overlapping window noise predictions to obtain a noise prediction for the shared panorama latent.
We apply the spectral transition to this shared latent using a two-dimensional Fourier transform and a radial low-frequency mask, with frequencies normalized by the Nyquist frequency.

\begin{table}[ht]
	\centering
	\color{black}
	\caption{\textbf{Default sampler and \ours{} settings by environment.} Local lengths and overlaps count states for planning. Panorama window sizes are in pixels, and overlap is horizontal. AntMaze settings apply to the 2D, 15D, and 29D planners. Cube uses $16$ candidates for Single and Double, and $8$ for Triple and Quadruple.}
	\label{tab:impl_hyperparams}
	\vspace{-1mm}
	\small
	\setlength{\tabcolsep}{4pt}
	\renewcommand{\arraystretch}{1.12}
	\resizebox{\textwidth}{!}{%
	\begin{tabular}{lcccccc}
		\toprule
		\textbf{Parameter} & \textbf{PointMaze} & \textbf{AntMaze} & \makecell{\textbf{Humanoid}\\\textbf{Maze}} & \textbf{Cube} & \textbf{AntSoccer} & \textbf{Panorama} \\
		\midrule
		Local length / window & 160 & 160 & 336 & 160 & 160 & $512\times512$ \\
		Overlap & 56 & 56 & 128 & 56 & 56 & $50\%$ \\
		DDIM steps & 50 & 50 & 50 & 50 & 50 & 50 \\
		Guidance weight & 2.0 & 2.0 & 2.0 & 2.0 & 2.0 & 7.5 \\
		Base DDIM $\eta$ & 1.0 & 1.0 & 1.0 & 1.0 & 1.0 & 0.0 \\
		Initial candidates & 40 & 40 & 40 & 16 / 8 & 40 & 1 \\
		\midrule
		Noise-level threshold $\gamma$ & \textbf{0.2} & \textbf{0.2} & \textbf{0.2} & \textbf{0.2} & \textbf{0.2} & \textbf{0.2} \\
		Spectral bandwidth $\rho$ & \textbf{0.25} & \textbf{0.25} & \textbf{0.25} & \textbf{0.25} & \textbf{0.25} & \textbf{0.25} \\
		\bottomrule
	\end{tabular}}
\end{table}
\par\endgroup

\begingroup\color{black}
\subsection{Baseline Implementations}
\label{app:baselines}
\paragraph{GSC and CompDiffuser.}
We use the CompDiffuser implementation and pretrained local models described in \cref{app:arch}.
GSC composes the same local planners by averaging their noise predictions on the overlaps.
\paragraph{CDGS.}
We use the official CDGS implementation\footnote{\url{https://github.com/UtkarshMishra04/CDGS_ogbench}} with the same pretrained local planners.
CDGS searches over candidate plans through iterative resampling and likelihood-based pruning, which require additional denoiser evaluations.
\paragraph{ECD.}
We apply the bridge and boundary-reaction corrections from the official ECD implementation\footnote{\url{https://github.com/GradientSpaces/ECD}} after each local sampling update.
For the 2D maze planners, the boundary reaction uses a Laplacian approximation computed by a tridiagonal solve along the planning horizon.
For panoramas, the correction operates along the horizontal axis of each window.
\paragraph{SyncDiffusion.}
For panorama generation, SyncDiffusion \citep{lee2023syncdiffusion} applies gradients of an LPIPS loss between decoded denoised window predictions to encourage perceptual consistency.

\subsection{Panorama Protocol and Metrics}
\label{app:pano_metrics}
Following \citet{mishra2026compositional}, we generate $512\times4608$ panoramas with Stable Diffusion 2.0 base \citep{rombach2022high} by composing $17$ windows of $512\times512$ with $50\%$ horizontal overlap.
The quantitative evaluation uses $14$ prompts and $10$ random seeds per prompt, yielding $140$ panoramas per method.
All methods use the same prompts and seeds, a $50$-step diffusion schedule, and classifier-free guidance weight $7.5$.

Following SyncDiffusion \citep{lee2023syncdiffusion}, we divide each panorama into $9$ non-overlapping $512\times512$ crops for evaluation.
Intra-LPIPS \citep{zhang2018unreasonable} measures perceptual consistency as the mean VGG-LPIPS distance over all $36$ crop pairs.
Intra-Style-L \citep{gatys2016image} measures style consistency as the mean VGG-19 Gram-matrix loss over these pairs.
We report the latter in units of $10^{-3}$.
CLIP-S \citep{radford2021learning, hessel2021clipscore} measures alignment with the text prompt using ViT-B/16 CLIP scores averaged over the crops.
For each quality metric, \cref{tab:pano} reports the mean and standard deviation across the $140$ panoramas.

Generation time is reported as the mean and standard deviation over $10$ runs for each method.

\subsection{Compute Resources}
\label{app:compute}
All planning evaluations and panorama generation experiments use a single NVIDIA RTX A6000 GPU.
\par\endgroup

\clearpage
\section{Additional Results}
\label{app:add_results}

\begingroup\color{black}
\subsection{Visual Comparison of Denoising Processes}
\label{app:dev_denoising}
\cref{fig:dev_denoising} compares the denoising processes of CompDiffuser and \ours{} on Task~4 of \texttt{AntMaze-Giant-Stitch}, using the same pretrained local model and start and goal conditions.
As the noise level decreases, CompDiffuser retains an infeasible trajectory through maze walls, illustrating persistent mode-averaging.
In \ours{}, maximal-noise transitions allow the overlap states to be revised through denoising conditioned on neighboring local plans, as described in \cref{sec:method_maxcd}.
At low noise levels, the original transition refines the trajectory into a coherent plan along the maze corridors.

\begin{figure}[!htbp]
    \centering
    \includegraphics[width=\linewidth]{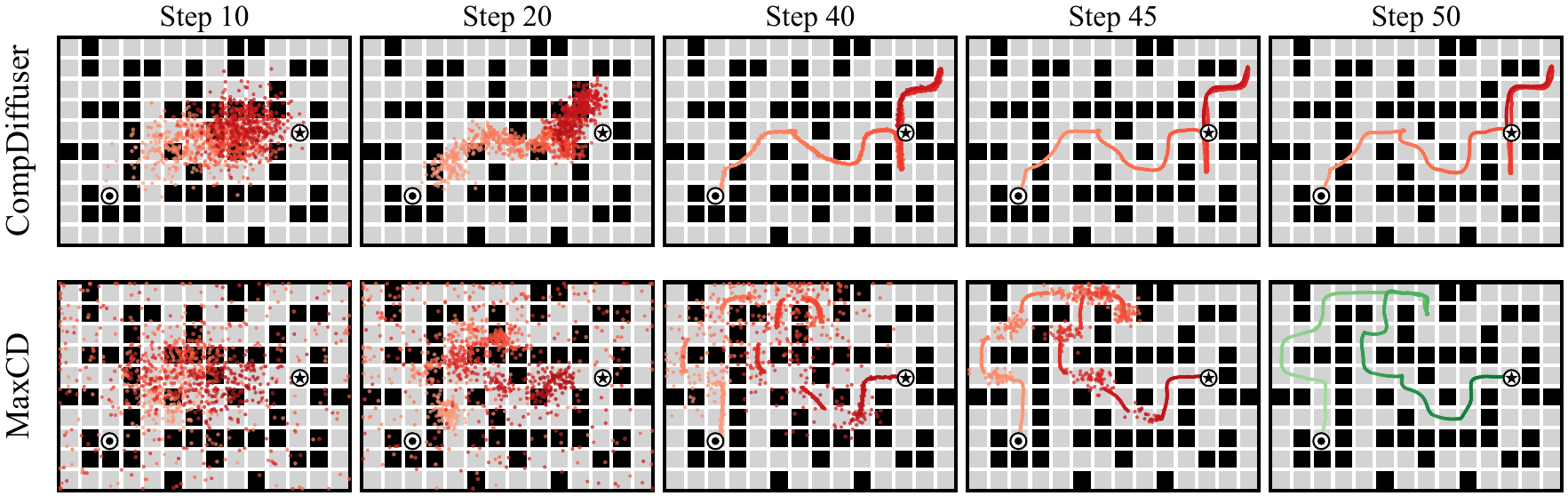}
    \caption{\textbf{Resolving mode-averaging with maximal-noise transitions.} CompDiffuser (top) and \ours{} (bottom) on \texttt{AntMaze-Giant-Stitch} Task~4 with the same start and goal. Columns show noisy trajectory states after the indicated denoising steps and the final plans at step $50$. CompDiffuser retains an infeasible trajectory through walls, while \ours{} produces a coherent plan along the corridors. Invalid plans are red and valid plans are green.}
    \label{fig:dev_denoising}
\end{figure}

\clearpage

\begingroup\color{black}
\subsection{Additional Plan Quality Visualizations}
\label{app:plan_quality_viz}
\textcolor{black}{\cref{fig:plan_quality_antmaze_rest} extends the Task~4 comparison in \cref{fig:plan_quality} to all $5$ tasks of \texttt{AntMaze-Giant-Stitch}, using the same \ours{} setting across tasks.
In these visualizations, \ours{} produces a higher valid plan rate than CompDiffuser on every task, including Task~3, where the rate increases from $5\%$ to $60\%$.}
\cref{fig:plan_quality_pointmaze} provides the corresponding four-method comparisons on all $5$ tasks of \texttt{PointMaze-Giant-Stitch}.

\begin{figure}[!htbp]
	\centering
	\color{black}
\includegraphics[width=0.98\linewidth,height=0.72\textheight,keepaspectratio]{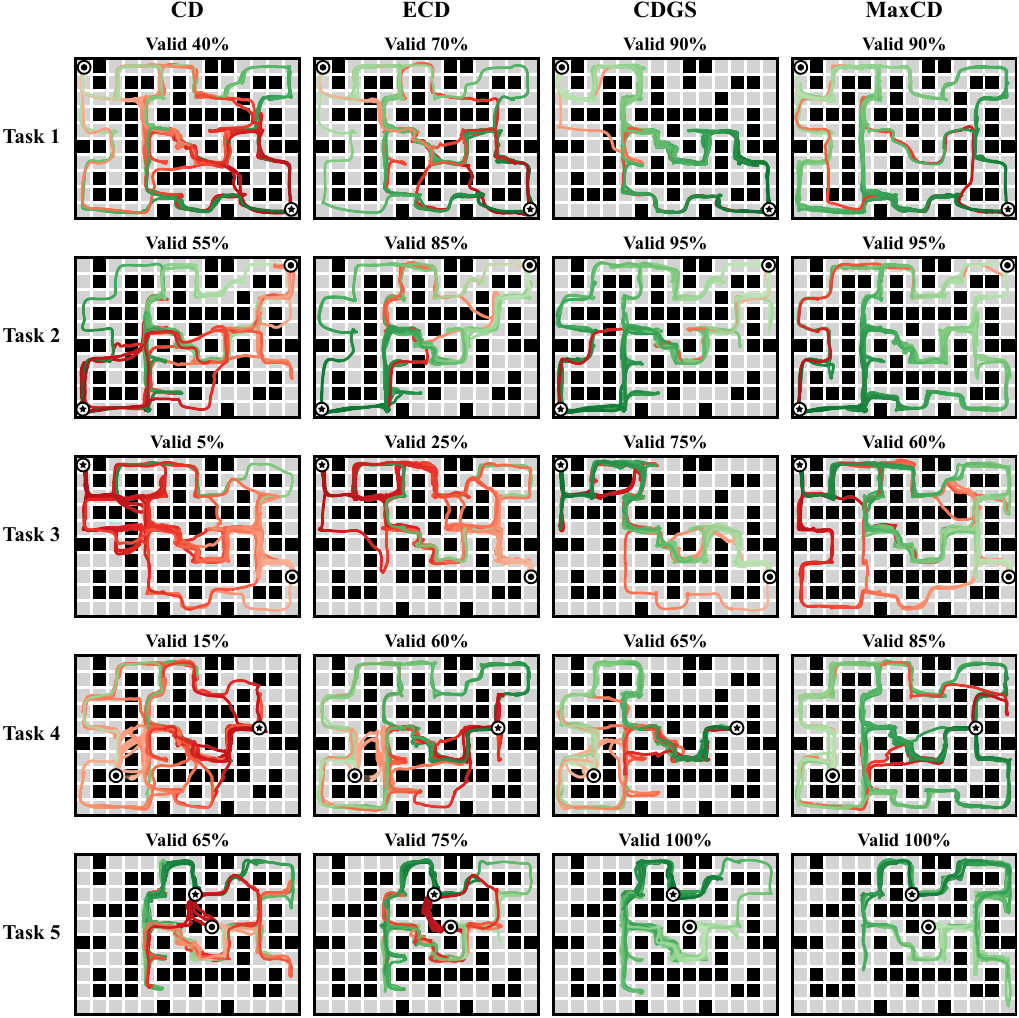}
\caption{\textbf{Additional plan quality comparisons on \texttt{AntMaze-Giant-Stitch}.} Rows show Tasks~1--5, and columns show CD, ECD, CDGS, and \ours{} from left to right. Each panel shows $20$ plans. Plans crossing walls are red, and valid plans are green. Percentages indicate the valid plan rate.}
	\label{fig:plan_quality_antmaze_rest}
\end{figure}
\clearpage
\begin{figure}[!htbp]
    \centering
    \includegraphics[width=0.98\linewidth,height=0.82\textheight,keepaspectratio]{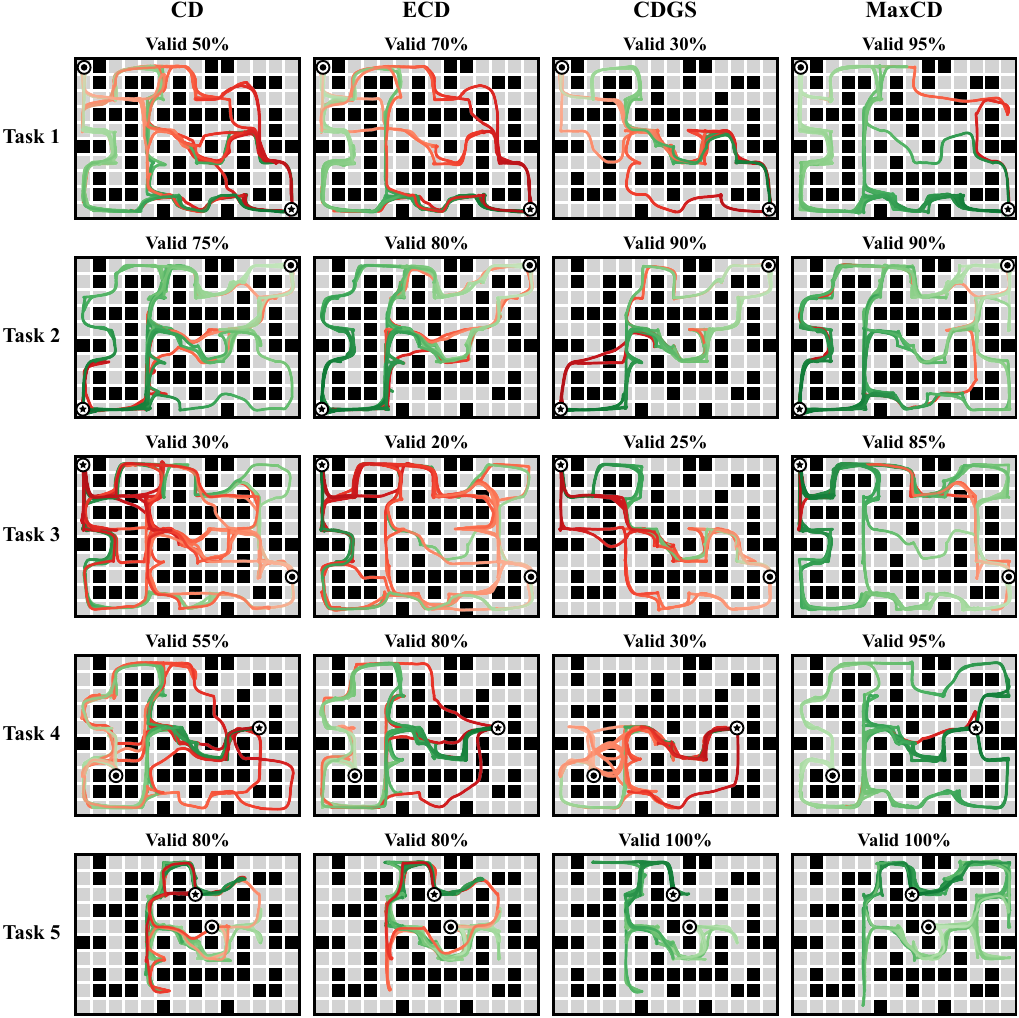}
    \caption{\textbf{Additional plan quality comparisons on \texttt{PointMaze-Giant-Stitch}.} Rows show Tasks~1--5, and columns show CD, ECD, CDGS, and \ours{} from left to right. Each panel shows $20$ plans. Plans crossing walls are red, and valid plans are green. Percentages indicate the valid plan rate.}
    \label{fig:plan_quality_pointmaze}
\end{figure}
\par\endgroup

\clearpage
\subsection{Full-State Plan Visualizations}
\label{app:dev_state_plans}
\cref{fig:dev_ant_plans} compares full-state plans generated by CompDiffuser and \ours{} on \texttt{AntMaze-Large-Stitch}, using the 29D pretrained local model evaluated in \cref{tab:ablation_spectral}.

\begin{figure}[htbp]
    \centering
    \includegraphics[width=\linewidth]{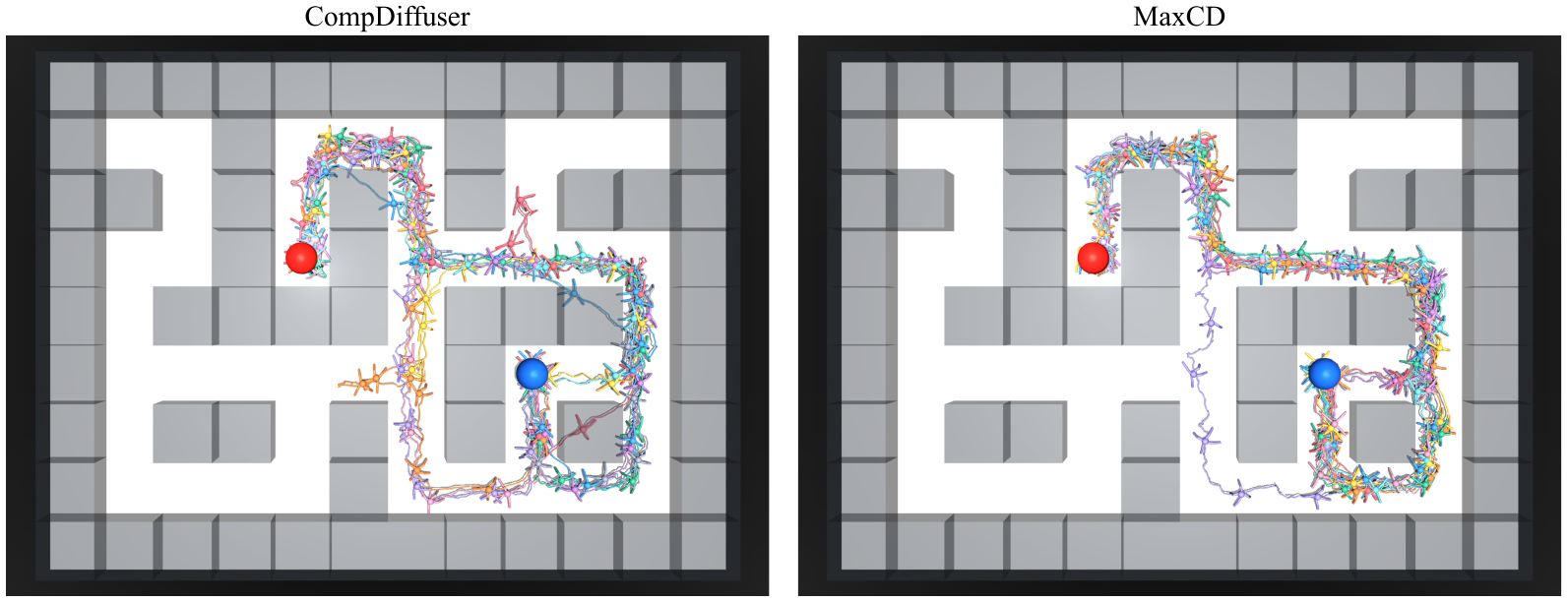}
    \caption{\textbf{Full-state plans on \texttt{AntMaze-Large-Stitch}.} Ten plans per method on Task~4, with a different color for each plan. Applying maximal-noise transitions helps generate coherent long-horizon plans that follow the maze corridors. Ant configurations are reconstructed from the predicted positions and joint angles at regularly spaced locations along each path. Blue and red spheres mark the start and goal cells.}
    \label{fig:dev_ant_plans}
\end{figure}

\clearpage
\subsection{Cube Manipulation Rollouts}
\label{app:dev_cube}
\cref{fig:dev_cube_task,fig:dev_cube_execution} show \texttt{Cube-Triple} rollouts executed with \ours{}, complementing the success rates in \cref{tab:manipulation}.
A goal-conditioned DQL controller executes the composed plans, as described in \cref{app:arch}.
The arm moves the cubes to their target positions in \cref{fig:dev_cube_task} and stacks them in \cref{fig:dev_cube_execution}.

\begin{figure}[htbp]
    \centering
    \includegraphics[width=\linewidth]{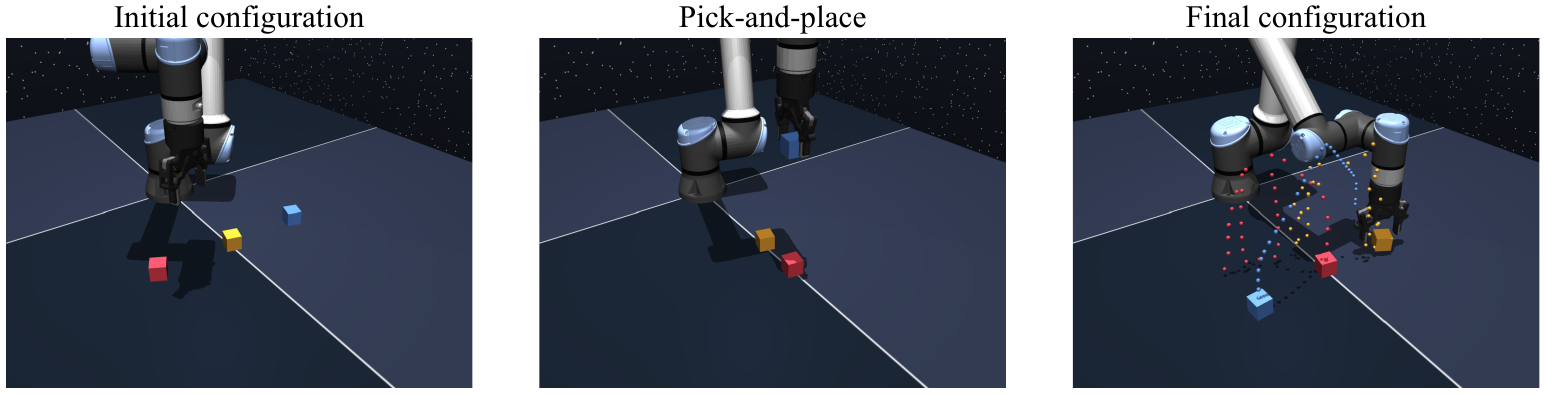}
    \caption{\textbf{Cube manipulation with \ours{}.} Initial, intermediate, and final configurations on \texttt{Cube-Triple} Task~2. Colored points in the final panel trace the executed cube trajectories.}
    \label{fig:dev_cube_task}
\end{figure}

\begin{figure}[htbp]
    \centering
    \includegraphics[width=\linewidth]{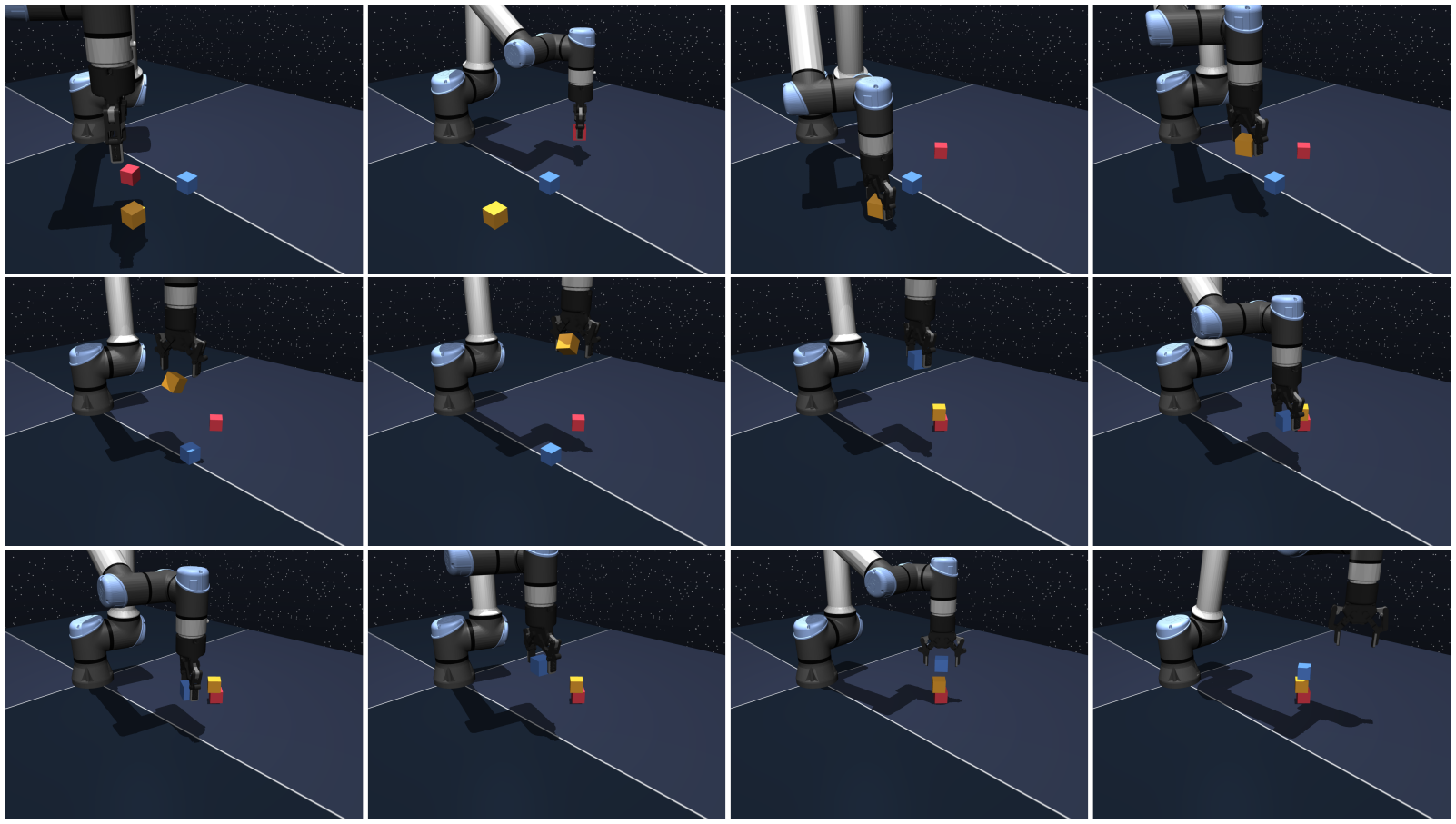}
    \caption{\textbf{Stacking three cubes with \ours{}.} Frames from a \texttt{Cube-Triple} Task~5 rollout, ordered from left to right and top to bottom. The UR5e arm stacks three cubes through pick-and-place actions.}
    \label{fig:dev_cube_execution}
\end{figure}

\clearpage
\begingroup\color{black}
\subsection{Additional Ablation Studies}
\label{app:add_ablation}
We vary $\gamma$ and $\rho$ one at a time, keeping the other at its default in \cref{tab:impl_hyperparams}.
Both ablations use the \texttt{Stitch} datasets, with 2D position planners on \texttt{PointMaze-Giant} and \texttt{AntMaze-Giant}, and 15D and 29D state planners on \texttt{AntMaze-Large}.
The default values, $\gamma=0.2$ and $\rho=0.25$, are shared across OGBench and panorama generation.
The highest mean success rates in each row are shown in \textbf{bold}, including ties.

\paragraph{Noise-Level Threshold.}
\cref{tab:ablation_gamma} compares $\gamma\in\{0,0.1,0.2,0.3\}$ with $\rho=0.25$ fixed.
Larger values of $\gamma$ leave more final denoising steps for the original transition, while $\gamma=0$ applies maximal-noise transitions throughout.
This comparison examines how retaining the original transition at low noise levels affects planning performance.

\begin{table}[htbp]
	\centering
	\color{black}
	\caption{\textbf{Ablation on the noise-level threshold $\gamma$.} Success rates on \texttt{Stitch} datasets, with $\rho=0.25$. State dimensions are shown beside each environment. The last row averages the four settings. Best mean success rates are bold.}
	\label{tab:ablation_gamma}
	\vspace{-2mm}
	\footnotesize
	\setlength{\tabcolsep}{5pt}
	\begin{tabular}{lccccc}
		\toprule
		\textbf{Environment} & \textbf{CD} & $\gamma=0$ & $0.1$ & \makecell{$0.2$\\(default)} & $0.3$ \\
		\midrule
\texttt{PointMaze-Giant} (2D) & \valstd{69}{3} & \valstd{92}{2} & \valstd{90}{2} & \valstd{94}{2} & \valstd{\mathbf{95}}{2} \\
\texttt{AntMaze-Giant} (2D) & \valstd{67}{3} & \valstd{80}{2} & \valstd{79}{2} & \valstd{\mathbf{88}}{2} & \valstd{86}{2} \\
\texttt{AntMaze-Large} (15D) & \valstd{63}{4} & \valstd{69}{3} & \valstd{\mathbf{77}}{3} & \valstd{\mathbf{77}}{3} & \valstd{67}{3} \\
\texttt{AntMaze-Large} (29D) & \valstd{65}{5} & \valstd{69}{4} & \valstd{62}{4} & \valstd{\mathbf{71}}{4} & \valstd{\mathbf{71}}{4} \\
		\midrule
Mean & $66.0$ & $77.5$ & $77.0$ & $\mathbf{82.5}$ & $79.8$ \\
		\bottomrule
	\end{tabular}
\end{table}

\paragraph{Spectral Bandwidth.}
\cref{tab:ablation_rho} evaluates $\rho\in\{0.1,0.25,0.5,1\}$ with $\gamma=0.2$ fixed.
At $\rho=1$, the transition is applied to all frequency components, recovering \ours{} without the spectral split in \cref{tab:ablation_spectral}.

\begin{table}[htbp]
	\centering
	\color{black}
	\caption{\textbf{Ablation on the spectral bandwidth $\rho$.} Success rates on \texttt{Stitch} datasets, with $\gamma=0.2$. State dimensions are shown beside each environment. The last row averages the four settings. Best mean success rates are bold.}
	\label{tab:ablation_rho}
	\vspace{-2mm}
	\footnotesize
	\setlength{\tabcolsep}{5pt}
	\begin{tabular}{lccccc}
		\toprule
		\textbf{Environment} & \textbf{CD} & $\rho=0.1$ & \makecell{$0.25$\\(default)} & $0.5$ & $1$ \\
		\midrule
\texttt{PointMaze-Giant} (2D) & \valstd{69}{3} & \valstd{\mathbf{94}}{2} & \valstd{\mathbf{94}}{2} & \valstd{92}{2} & \valstd{93}{2} \\
\texttt{AntMaze-Giant} (2D) & \valstd{67}{3} & \valstd{87}{2} & \valstd{\mathbf{88}}{2} & \valstd{84}{2} & \valstd{83}{2} \\
\texttt{AntMaze-Large} (15D) & \valstd{63}{4} & \valstd{70}{3} & \valstd{\mathbf{77}}{3} & \valstd{76}{3} & \valstd{65}{5} \\
\texttt{AntMaze-Large} (29D) & \valstd{65}{5} & \valstd{68}{4} & \valstd{\mathbf{71}}{4} & \valstd{66}{4} & \valstd{66}{5} \\
		\midrule
Mean & $66.0$ & $79.8$ & $\mathbf{82.5}$ & $79.5$ & $76.8$ \\
		\bottomrule
	\end{tabular}
\end{table}

With the fixed configuration in \cref{tab:impl_hyperparams}, $\gamma=0.2$ and $\rho=0.25$, \ours{} improves planning performance over CD and panorama quality over GSC across diverse tasks without tuning these hyperparameters separately for each task.
The improvements over CD are also maintained across most tested values of $\gamma$ and $\rho$ in \cref{tab:ablation_gamma,tab:ablation_rho}.

\clearpage
\paragraph{Overlap Restriction.}
\label{app:dev_overlap}
We compare applying the spectral transition in \cref{eq:spectral} to full local plans with restricting it to the overlaps of interior local plans as in \cref{eq:masked}.
Both variants use the same noise-level threshold and spectral bandwidth.
In \cref{tab:dev_overlap}, overlap restriction increases the average success rate across the six environments from $89.7\%$ to $94.3\%$. This restriction helps overlap states escape mode-averaging while preserving local plan quality through the original transition elsewhere.

\begin{table}[htbp]
\centering
\color{black}
\caption{\textbf{Ablation on overlap restriction.} Success rates as mean $\pm$ standard deviation on the \texttt{Stitch} datasets. Both variants use $\gamma=0.2$ and $\rho=0.25$. The last row averages the six environment means.}
\label{tab:dev_overlap}
\small
\setlength{\tabcolsep}{10pt}
\begin{tabular}{lcc}
\toprule
\textbf{Environment} & \textbf{Full local plans} & \textbf{Overlaps (MaxCD)} \\
\midrule
\texttt{PointMaze-Medium} & \valstd{\mathbf{100}}{0} & \valstd{\mathbf{100}}{0} \\
\texttt{PointMaze-Large} & \valstd{94}{4} & \valstd{\mathbf{100}}{0} \\
\texttt{PointMaze-Giant} & \valstd{\mathbf{95}}{2} & \valstd{94}{2} \\
\texttt{AntMaze-Medium} & \valstd{92}{2} & \valstd{\mathbf{97}}{2} \\
\texttt{AntMaze-Large} & \valstd{71}{4} & \valstd{\mathbf{87}}{2} \\
\texttt{AntMaze-Giant} & \valstd{86}{2} & \valstd{\mathbf{88}}{2} \\
\midrule
Mean & $89.7$ & $\mathbf{94.3}$ \\
\bottomrule
\end{tabular}
\end{table}

\subsection{Planning-Time Comparison}
\label{app:planning_time}
\cref{tab:planning_time} compares CD, CDGS, ECD, and \ours{} on the \texttt{Stitch} datasets of \texttt{PointMaze-Giant} and \texttt{AntMaze-Giant}, with planning time measured on the same GPU.
Each timing includes sampling, candidate selection, and trajectory blending for the same budget of $40$ candidates.
CDGS requires additional denoiser evaluations for iterative resampling and DDIM inversion to rank candidate plans \citep{mishra2026compositional}.
ECD adds bridge and boundary-reaction corrections, with the latter computed through a tridiagonal solve in the 2D maze experiments \citep{sun2026energy}.
\ours{} reuses the denoised estimates from CD and changes only the transition, using noise sampling and Fourier transforms for the spectral split without additional denoiser evaluations.
On these tasks, \ours{} achieves higher success rates with only $7$--$10\%$ more planning time than CD, while reducing planning time by approximately $78\%$ relative to CDGS and $26$--$29\%$ relative to ECD.

\begin{table}[htbp]
	\centering
	\color{black}
	\caption{\textbf{Planning-time comparison.} Success rates from \cref{tab:locomotion} and wall-clock time per plan on \texttt{PointMaze-Giant-Stitch} and \texttt{AntMaze-Giant-Stitch}. Times are mean $\pm$ standard deviation over $10$ planning calls on the same GPU.}
	\label{tab:planning_time}
	\vspace{-2mm}
	\footnotesize
	\setlength{\tabcolsep}{7pt}
	\begin{tabular}{lcccc}
		\toprule
		\multirow{2}{*}[-0.7ex]{\textbf{Method}} & \multicolumn{2}{c}{\texttt{PointMaze-Giant}} & \multicolumn{2}{c}{\texttt{AntMaze-Giant}} \\
		\cmidrule(lr){2-3} \cmidrule(lr){4-5}
		 & \textbf{Success (\%)} & \textbf{Time (s)} & \textbf{Success (\%)} & \textbf{Time (s)} \\
		\midrule
		CD & \valstd{69}{3} & \valstd{\mathbf{9.13}}{0.19} & \valstd{67}{3} & \valstd{\mathbf{10.55}}{0.20} \\
		CDGS & \valstd{74}{3} & \valstd{46.21}{0.95} & \valstd{83}{3} & \valstd{50.36}{0.77} \\
		ECD & \valstd{81}{2} & \valstd{13.59}{0.25} & \valstd{81}{2} & \valstd{15.87}{0.26} \\
		\ours & \valstd{\mathbf{94}}{2} & \valstd{10.00}{0.25} & \valstd{\mathbf{88}}{2} & \valstd{11.32}{0.28} \\
		\bottomrule
	\end{tabular}
\end{table}
\endgroup

\clearpage
\subsection{Comparison with RCD}
\label{app:rcd}
RCD \citep{lee2026refining} guides the sampling of the composed plan with the gradient of a self-reconstruction error of the pretrained model, used as a density proxy, together with an overlap consistency term.
It adds guidance gradients that require backpropagation through the denoiser, whereas \ours{} changes the transition and adds neither denoiser evaluations nor gradients (\cref{app:planning_time}).
We compare the two methods on the 15D and 29D state planners of \cref{tab:ablation_spectral} and on panorama generation, running the released implementation of RCD with its default hyperparameters.

\cref{tab:rcd_highdim} compares RCD with CD and \ours{} on \texttt{AntMaze-Large-Stitch} and \texttt{AntMaze-Giant-Stitch} with the 2D, 15D, and 29D planners.
The 2D results of RCD are taken from \citet{lee2026refining}.
For the 15D and 29D planners, RCD uses the same pretrained planners, candidate budget, selection rule, and replanning settings as CD and \ours{}, with the hyperparameters that its authors use for all of their benchmarks (probe ratio $0.40$, guidance weight $0.25$, overlap weight $0.5$).
On the 2D planners RCD is above \ours{}. On the 15D and 29D planners RCD stays within $5$ points of CD, while \ours{} improves on CD by $6$ to $21$ points.

\begin{table}[htbp]
	\centering
	\caption{\textbf{Comparison with RCD on \texttt{AntMaze-Stitch}.} Success rates as mean $\pm$ standard deviation over five seeds. The 2D results of RCD are taken from \citet{lee2026refining}. CD and \ours{} are from \cref{tab:ablation_spectral}.}
	\label{tab:rcd_highdim}
	\vspace{-2mm}
	\footnotesize
	\setlength{\tabcolsep}{8pt}
	\begin{tabular}{llccc}
		\toprule
		\textbf{Size} & \textbf{Method} & \textbf{2D} & \textbf{15D} & \textbf{29D} \\
		\midrule
		\multirow{3}{*}{Large} & CD & \valstd{89}{2} & \valstd{63}{4} & \valstd{65}{5} \\
		 & RCD & \valstd{\mathbf{91}}{2} & \valstd{65}{4} & \valstd{65}{5} \\
		 & \ours & \valstd{87}{2} & \valstd{\mathbf{77}}{3} & \valstd{\mathbf{71}}{4} \\
		\midrule
		\multirow{3}{*}{Giant} & CD & \valstd{67}{3} & \valstd{40}{3} & \valstd{25}{3} \\
		 & RCD & \valstd{\mathbf{89}}{2} & \valstd{45}{3} & \valstd{27}{4} \\
		 & \ours & \valstd{88}{2} & \valstd{\mathbf{61}}{4} & \valstd{\mathbf{45}}{3} \\
		\bottomrule
	\end{tabular}
\end{table}

\cref{tab:rcd_pano} compares RCD on the panorama sampler of GSC under the protocol of \cref{tab:pano}, with the panorama settings of its released implementation (overlap weight $1.5$, guidance every $2$ steps, normalized gradients).
We swept its guidance weight $w \in \{0.5, 1, 2\}$ and probe ratio $\in \{0.1, 0.2, 0.4\}$ and report the best setting, $w = 1$ and probe ratio $0.2$.
RCD matches GSC on Intra-LPIPS and CLIP-S and has a higher Intra-Style-L, so its guidance does not improve the consistency of the composed panorama on this sampler, whereas \ours{} improves both consistency metrics and CLIP-S.

\begin{table}[htbp]
	\centering
	\caption{\textbf{Comparison with RCD on panoramic image generation.} Mean $\pm$ standard deviation over $140$ panoramas under the protocol of \cref{tab:pano}. GSC and \ours{} rows are from \cref{tab:pano}.}
	\label{tab:rcd_pano}
	\vspace{-2mm}
	\footnotesize
	\setlength{\tabcolsep}{8pt}
	\begin{tabular}{lccc}
		\toprule
		\textbf{Method} & \textbf{Intra-LPIPS} $\downarrow$ & \textbf{Intra-Style-L} $\downarrow$ & \textbf{CLIP-S} $\uparrow$ \\
		\midrule
		GSC & \valstd{0.70}{0.06} & \valstd{3.98}{3.44} & \valstd{32.47}{1.85} \\
		RCD & \valstd{0.71}{0.06} & \valstd{6.18}{5.05} & \valstd{32.49}{1.79} \\
		\ours & \valstd{\mathbf{0.57}}{0.06} & \valstd{\mathbf{2.56}}{2.35} & \valstd{\mathbf{32.92}}{2.24} \\
		\bottomrule
	\end{tabular}
\end{table}

\subsection{Noise Level Between the Base Sampler and the Maximum}
\label{app:noise_level}
\ours{} replaces the original transition on the low-frequency band of the overlaps by the maximal-noise transition with variance $s_{t-1}^2=1-\alpha_{t-1}$.
To examine whether the maximal value matters, we set $\sigma_t^2=\lambda s_{t-1}^2$ on this band with $\lambda\in\{0.25,0.5,0.75\}$, keeping the coefficient $\sqrt{s_{t-1}^2-\sigma_t^2}$ of the predicted noise direction and all other settings of \ours{}, so that $\lambda=1$ is \ours{}.
\cref{tab:noise_level} reports the success rates on \texttt{PointMaze-Giant} and \texttt{AntMaze-Giant} under the protocol of \cref{tab:locomotion}, five seeds with $100$ episodes each. The CD and \ours{} columns are the results of \cref{tab:locomotion}.
Success increases with $\lambda$ and is highest at the maximal value.
On \texttt{PointMaze-Giant}, $\lambda=0.25$ lowers the success rate of the original transition from $69$ to $59$. On \texttt{AntMaze-Giant}, it leaves the success rate at the level of the original transition ($70$ and $67$).
The gain of \ours{} therefore does not come from additional noise alone.
It appears only as $\lambda$ approaches $1$, where the retained direction vanishes and the overlap state is redrawn from the denoised estimate at every step.

\begin{table}[htbp]
	\centering
	\caption{\textbf{Ablation on the noise level $\lambda$ of the overlap transition.} Success rates as mean $\pm$ standard deviation on the \texttt{Stitch} datasets, with $\gamma=0.2$ and $\rho=0.25$. $\lambda$ scales the variance of the low-frequency overlap transition, and $\lambda=1$ is \ours{}.}
	\label{tab:noise_level}
	\vspace{-2mm}
	\footnotesize
	\setlength{\tabcolsep}{6pt}
	\begin{tabular}{lccccc}
		\toprule
		\textbf{Environment} & \textbf{CD} & $\lambda=0.25$ & $0.5$ & $0.75$ & $1$ (\ours) \\
		\midrule
		\texttt{PointMaze-Giant} & \valstd{69}{3} & \valstd{59}{3} & \valstd{73}{3} & \valstd{86}{2} & \valstd{\mathbf{94}}{2} \\
		\texttt{AntMaze-Giant} & \valstd{67}{3} & \valstd{70}{3} & \valstd{81}{2} & \valstd{83}{2} & \valstd{\mathbf{88}}{2} \\
		\bottomrule
	\end{tabular}
\end{table}

\subsection{First-Plan Validity and Execution Outcome}
\label{app:validity_outcome}
\cref{fig:plan_quality,fig:plan_quality_antmaze_rest} measure the validity of sampled plans, while \cref{tab:locomotion} measures execution success with replanning.
To relate the two, we record for every evaluation episode ($5$ seeds, $100$ episodes each) whether the first executed plan is valid (no sampled position inside a wall cell) and whether the episode succeeds (\cref{tab:validity_outcome}).
The two methods differ mainly in how often the first executed plan is valid ($33\%$ against $79\%$ on \texttt{AntMaze-Giant}, $47\%$ against $87\%$ on \texttt{PointMaze-Giant}).
Given a valid first plan, failures are rare for both ($6$ of the $33$ such episodes for CD and $8$ of $79$ for \ours{} on \texttt{AntMaze-Giant}, $1$ of $47$ and $1$ of $87$ on \texttt{PointMaze-Giant}), so the gain of \ours{} does not come from fewer failures on valid plans.
Given an invalid first plan, both methods often recover by replanning, and \ours{} recovers more often ($17$ of the $21$ such episodes against $40$ of $67$ for CD on \texttt{AntMaze-Giant}, $8$ of $13$ against $23$ of $53$ on \texttt{PointMaze-Giant}), as the replans are drawn by the same sampler.
The failures that \ours{} removes are therefore those after an invalid first plan, which drop from $27\%$ to $4\%$ of the episodes on \texttt{AntMaze-Giant} and from $30\%$ to $5\%$ on \texttt{PointMaze-Giant}, through fewer invalid first plans and more recoveries.
Successful episodes also need fewer replans with \ours{} (on average $1.7$ against $2.7$ on \texttt{AntMaze-Giant} and $0.3$ against $0.9$ on \texttt{PointMaze-Giant}).

\begin{table}[htbp]
	\centering
	\caption{\textbf{First-plan validity and execution outcome.} Percentage of evaluation episodes, mean $\pm$ standard deviation over $5$ seeds with $100$ episodes each. A first plan is valid if no sampled position lies inside a wall cell.}
	\label{tab:validity_outcome}
	\vspace{-2mm}
	\footnotesize
	\setlength{\tabcolsep}{5pt}
	\begin{tabular}{llcccc}
		\toprule
		\textbf{Environment} & \textbf{Method} & \textbf{Success} & \makecell{\textbf{Valid}\\\textbf{first plan}} & \makecell{\textbf{Fail after}\\\textbf{valid plan}} & \makecell{\textbf{Fail after}\\\textbf{invalid plan}} \\
		\midrule
		\multirow{2}{*}{\texttt{AntMaze-Giant}} & CD & \valstd{67}{3} & \valstd{33}{5} & \valstd{6}{1} & \valstd{27}{4} \\
		 & \ours & \valstd{88}{2} & \valstd{79}{3} & \valstd{8}{2} & \valstd{4}{1} \\
		\midrule
		\multirow{2}{*}{\texttt{PointMaze-Giant}} & CD & \valstd{69}{3} & \valstd{47}{3} & \valstd{1}{2} & \valstd{30}{4} \\
		 & \ours & \valstd{94}{2} & \valstd{87}{2} & \valstd{1}{1} & \valstd{5}{1} \\
		\bottomrule
	\end{tabular}
\end{table}

\subsection{Distribution Shift of the Maximal-Noise Transition}
\label{app:shift_toy}
Because the maximal-noise transition replaces the retained noise direction by fresh noise, it could change the sampling distribution even for a single sample with an exact denoiser.
To measure this shift without composition, we sample a one-dimensional Gaussian mixture with weights $0.5/0.3/0.2$, means $-3/0/3$, and standard deviations $0.5/1.0/0.5$, using the exact posterior mean as the denoised estimate and the cosine schedule and the $50$ DDIM steps used by the planners ($T=512$).
Only the transition differs between samplers.
\cref{tab:shift_toy} reports the fraction of samples in each component and the standard deviation within each component over $200{,}000$ samples.
DDIM and DDPM reproduce the mixture, while the maximal-noise transition moves weight toward the heaviest component (from $0.50$ to $0.62$) and shrinks the spread within each component by $25$ to $30\%$.
An intermediate noise level ($\lambda=0.5$ in the notation of \cref{app:noise_level}) reduces the shift.
In compositional planning, this contraction is the intended effect on overlaps, where it moves a low-density mode-averaged state toward a mode.
Elsewhere it is a cost, which the restriction of \ours{} to overlaps, low frequencies, and $t/T>\gamma$ limits (\cref{tab:ablation_gamma,tab:ablation_rho,tab:dev_overlap}).

\begin{table}[htbp]
	\centering
	\caption{\textbf{Sampling a Gaussian mixture with an exact denoiser under different transitions.} Fraction of samples in each component (true $0.50/0.30/0.20$) and standard deviation within each component (true $0.50/1.00/0.50$). The maximal-noise and $\lambda$ rows change the transition for $t/T>0.2$ as in \ours{}.}
	\label{tab:shift_toy}
	\vspace{-2mm}
	\footnotesize
	\setlength{\tabcolsep}{6pt}
	\begin{tabular}{lcc}
		\toprule
		\textbf{Transition} & \textbf{Component weights} & \textbf{Within-component std.} \\
		\midrule
		DDIM ($\sigma_t=0$) & $0.50/0.31/0.19$ & $0.49/0.88/0.48$ \\
		DDPM ($\eta=1$) & $0.50/0.30/0.20$ & $0.48/0.88/0.47$ \\
		Maximal noise & $0.62/0.24/0.14$ & $0.35/0.75/0.36$ \\
		$\lambda=0.5$ & $0.52/0.29/0.19$ & $0.41/0.83/0.41$ \\
		\bottomrule
	\end{tabular}
\end{table}

\subsection{Additional Qualitative Results}
\label{app:add_qual}
\textcolor{black}{\cref{fig:pano_app} compares the baselines on the landscape and corgi prompts of \cref{fig:pano}, using the same random seed for all methods.}
\textcolor{black}{\cref{fig:maxcd_prompts} shows additional panoramas generated by \ours{}.}

\begin{figure}[htbp]
	\centering
	\includegraphics[width=\linewidth]{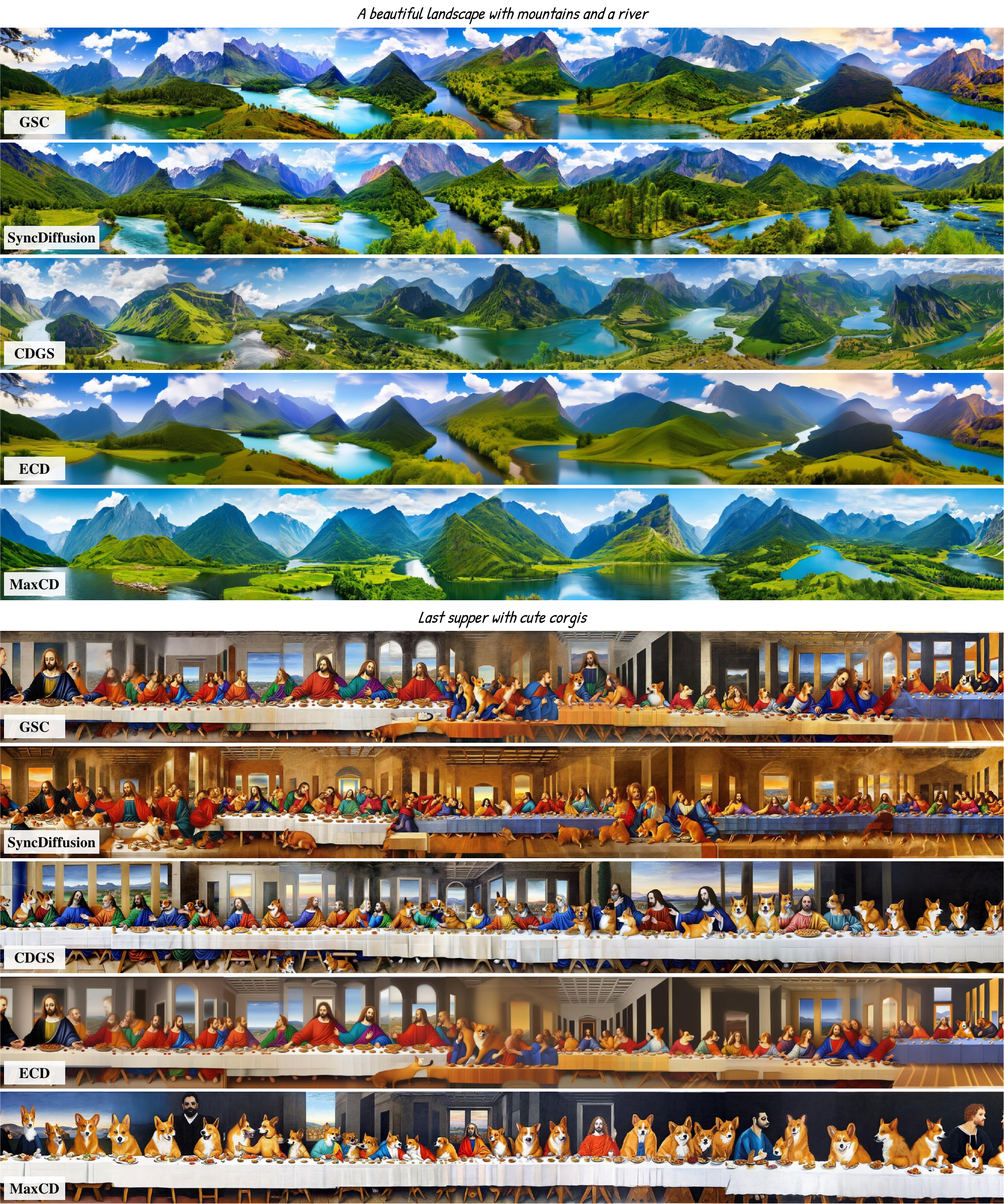}
	\vspace{-1mm}
	\caption{\textbf{Additional panorama comparisons.} Landscape and corgi examples for GSC, SyncDiffusion, CDGS, ECD, and \ours{}. All methods use the same prompt and random seed within each example.}
	\label{fig:pano_app}
\end{figure}

\clearpage
\begingroup\color{black}
\begin{figure}[p]
	\centering
	\includegraphics[width=\linewidth]{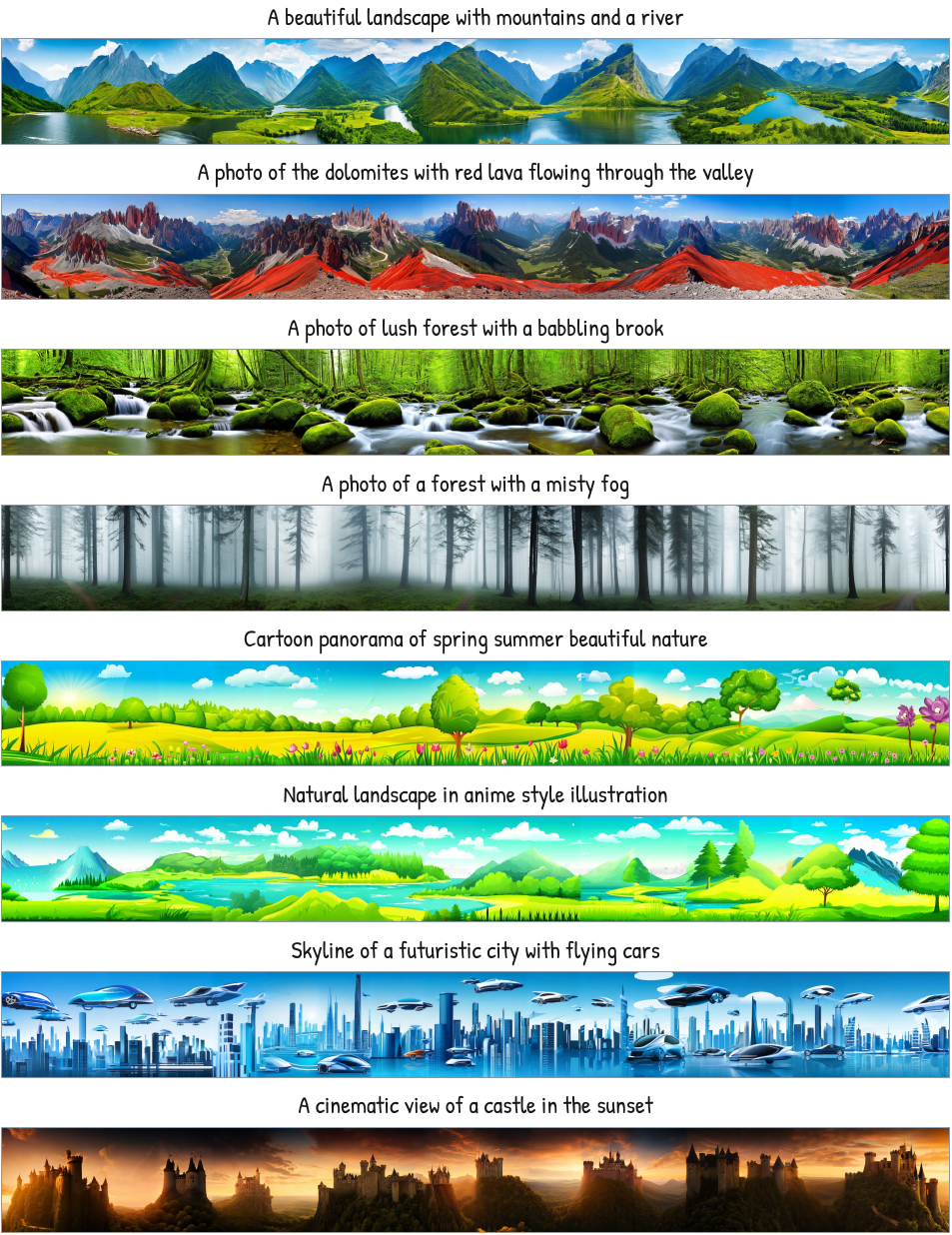}
	\caption{\textbf{Additional panoramas generated by \ours{}.} Each panorama is shown with its text prompt.}
	\label{fig:maxcd_prompts}
\end{figure}

\par\endgroup

\clearpage
\color{black}
\section{Baseline Result Sources}
\label{app:baseline_sources}
Scores for GCBC, GCIVL, GCIQL, QRL, CRL, and HIQL in \cref{tab:locomotion,tab:manipulation} are obtained under the episode limits in \cref{tab:env_datasets}, which follow the released CompDiffuser evaluation code.
For \texttt{pointmaze}, \texttt{antmaze-medium}, and \texttt{antmaze-large}, whose limits are the OGBench defaults, the scores are taken from Table~2 of \citet{park2025ogbench}.
For \texttt{antmaze-giant}, \texttt{humanoidmaze}, and \texttt{antsoccer}, we use the scores reported by \citet{luo2025generative}, who re-evaluated these methods under the same limits.
For \texttt{cube}, we re-evaluated them with the official OGBench implementation under the $2000$-step limit, following the OGBench protocol with $5$ seeds.
Results for GSC, CD, CDGS, ECD, and \ours{} are obtained from our own evaluations following the protocol in \cref{app:eval_protocol}.
\endgroup

\end{document}